\documentclass[a4paper,fleqn]{cas-sc}
\usepackage{graphics,color}
\usepackage{epsfig}
\usepackage{hyperref}
\hypersetup{
	colorlinks, 
	linkcolor=blue,
	citecolor=blue}
\usepackage{amsmath}
\usepackage{booktabs}
\usepackage{adjustbox}
\usepackage{amsfonts}
\usepackage{graphicx}
\usepackage{amssymb}
\usepackage{float}
\usepackage{amsthm}
\usepackage{algorithm}
\usepackage{algorithmic}
\usepackage{subcaption}
\usepackage{tabularx}
\usepackage{caption}
\usepackage{natbib}
\usepackage{array}
\usepackage{multirow}
\usepackage{float}

\newtheorem{theorem}{Theorem}
\newtheorem{proposition}{Proposition}
\newtheorem{assumption}{Assumption}
\newtheorem{property}{Property}

\DeclareMathOperator{\Tr}{Tr}
\DeclareMathOperator{\softplus}{softplus}

\DeclareMathOperator{\diag}{diag}
\newcommand{\R}{\mathbb{R}}
\newcommand{\E}{\mathbb{E}}
\newcommand{\dd}{\mathrm{d}}

\newcommand{\norm}[1]{\left\lVert #1 \right\rVert}

\usepackage{etoolbox}
 
\makeatletter
\patchcmd{\pprintMaketitle}{\clearpage}{}{}{}
\makeatother
\def\tsc#1{\csdef{#1}{\textsc{\lowercase{#1}}\xspace}}
\tsc{WGM}
\tsc{QE}
\tsc{EP}
\tsc{PMS}
\tsc{BEC}
\tsc{DE}
\makeatletter
\let\printorcid\relax
\makeatother
\begin{document}
	\let\WriteBookmarks\relax
	\def\floatpagepagefraction{1}
	\def\textpagefraction{.001}
	\shorttitle{}
	\shortauthors{S. Dhan, A. Bhambu and S. Natarajan}
	\title [mode = title]{Mean-Reverting Neural Controlled Stochastic Differential Equations for Financial Volatility Forecasting}  
	\author[1]{Sayan Dhan}[
	orcid=0009-0003-9980-6572
	]
	
	\ead{s.dhan@iitg.ac.in}
	
	\author[2]{Aryan Bhambu}[
   	orcid= 0009-0002-8583-5594]
	
	\ead{a.bhambu@iitg.ac.in}

	\author[1]{Selvaraju Natarajan}[
	orcid=0000-0002-7184-4193]
	\cormark[1]
	
	\ead{nselvaraju@iitg.ac.in}
	
	\affiliation[1]{organization={Department of Mathematics, Indian Institute of Technology Guwahati}, 
		city={Guwahati},
		postcode={781039}, 
		state={Assam},
		country={India}}
	
		\affiliation[2]{organization={IITB-Citadel Securities
				Quantitative Research Lab, Indian Institute of Technology Bombay}, 
		city={Mumbai},
		postcode={400076}, 
		state={Maharashtra},
		country={India}}
	
	\cortext[cor1]{Corresponding author}

	
\begin{abstract}
Accurate financial volatility forecasting is essential for risk
management but remains challenging due to volatility persistence, nonstationarity, and abrupt market fluctuations. Existing structured Neural SDEs incorporate observations through learned transformations rather than directly using changes in the observed path to drive latent dynamics. To address this limitation, we propose a mean-reverting neural controlled stochastic differential equation (ReC-SDE) that explicitly decomposes the latent drift into a learnable, coordinate-wise mean-reverting term and an observation-path-controlled neural term, while retaining multiplicative latent diffusion. This decomposition allows the model to respond directly to observed fluctuations while counteracting excessive latent state growth. To account for changing levels of latent variability, we further introduce a heteroskedastic mean-reverting neural controlled stochastic differential equation (HReC-SDE) with a novel variance-augmented diffusion mechanism that decouples the overall magnitude of stochastic variation from its coordinate-wise modulation. This mechanism combines a positive stochastic variance process motivated by continuous-time GARCH diffusion limits with bounded state-dependent diffusion. Under the stated assumptions, we establish finite-horizon well-posedness, variance positivity, dissipativity, and initial-state perturbation bounds, together with almost sure exponential stability of ReC-SDE under stronger conditions. Both proposed models consistently outperform all competing methods in mean squared error across the evaluated financial volatility series and achieve the best average performance ranks. HReC-SDE further achieves the lowest QLIKE on most evaluated series. Ablation experiments demonstrate the effectiveness of the proposed architectural components, while additional evaluations establish the point-forecasting advantages of ReC-SDE across varying forecast horizons and missing-observation settings.
\end{abstract}


\maketitle

\section{Introduction}
\label{sec:introduction}

Financial volatility measures variation in asset returns over time 
and is important for risk management, derivative pricing, portfolio 
allocation, and financial decision-making. Accurate volatility 
forecasts help investors and financial institutions assess market 
risk and make informed decisions, while inaccurate predictions may 
lead to an underestimation of potential financial losses. Despite 
established risk management frameworks, financial institutions remain 
exposed to substantial losses during unexpected events, such as the 
COVID-19 pandemic, geopolitical conflicts, and other market disruptions \cite{bhambu2025randomized}. 
Volatility is commonly measured by the standard deviation of asset 
returns \citep{markowitz1955portfolio}. Financial markets often exhibit 
persistent periods of high and low volatility, nonstationary behavior, 
and abrupt changes in return variability. These characteristics, 
together with conditional heteroskedasticity \citep{engle1982autoregressive}, make accurate volatility forecasting 
challenging as the underlying market dynamics and levels of variability 
change over time.

Several statistical models have been developed for financial volatility forecasting.  \cite{engle1982autoregressive} introduced the autoregressive conditional heteroskedasticity (ARCH) model to describe time-varying conditional variance using past squared return shocks. However, ARCH may require many lagged terms to represent persistent volatility. To address this limitation, \cite{bollerslev1986generalized} proposed the generalized ARCH (GARCH) model, which incorporates past conditional variances to model volatility persistence with fewer parameters. Although GARCH captures time-varying volatility, its standard formulation treats positive and negative shocks of equal magnitude symmetrically and requires parameter restrictions to ensure nonnegative variance. \cite{nelson1991} introduced exponential GARCH (EGARCH), which models the logarithm of conditional variance and allows asymmetric responses to return shocks without imposing the usual nonnegativity restrictions on the variance coefficients. However, standard GARCH-type models may not adequately capture the gradual decay of past shocks' effects on volatility. To address this issue, \cite{baillie1996} developed fractionally integrated GARCH (FIGARCH) to model long memory behavior in conditional variance. More recently, \cite{abdulla2022} examined asymmetric GARCH models, including APGARCH and AVGARCH, for exchange rate volatility under different error distributions.

However, traditional volatility models rely on predefined parametric structures and require parameter conditions for stationarity in their standard formulations. These restrictions may limit their flexibility in representing nonlinear and changing relationships in financial data. To address some of these limitations, researchers have explored neural network models that learn nonlinear relationships directly from observations. Multilayer perceptrons (MLPs) can approximate nonlinear functions \citep{hornik1989}, but they do not explicitly maintain information from previous time steps. Recurrent neural networks (RNNs) address this limitation by updating a hidden state using current observations and information from previous time steps \citep{elman1990}. However, standard RNNs may struggle to learn long-term dependencies because of vanishing gradients. To address this problem, long short-term memory (LSTM) networks use gated memory cells to retain information over longer sequences \citep{hochreiter1997}. Subsequently, gated recurrent units (GRUs) were introduced with a simpler gating structure that uses fewer parameters than LSTMs in common configurations \citep{cho2014}. Hybrid neural architectures incorporating GARCH-based information 
into MLP and extended LSTM networks have also been developed for 
financial volatility forecasting and risk assessment \citep{bhambu2025gamm,bera2026xlstm}. Although these models can learn temporal relationships, conventional implementations generally require task-specific training. To reduce this dependence, Chronos was introduced as a pretrained probabilistic forecasting model that uses tokenized time series and language model architectures for zero-shot forecasting \citep{ansari2024chronos}. However, Chronos primarily focuses on univariate forecasting, limiting its ability to incorporate relationships among multiple variables and external covariates. To address this limitation, Chronos-2 extends zero-shot forecasting to univariate, multivariate, and covariate-informed tasks through a group attention mechanism \citep{ansari2025chronos}.

The previously discussed forecasting models primarily operate on discrete observations. Continuous-time neural models provide an alternative approach by describing the evolution of the hidden state through differential equations. \cite{chen2018neuralode} introduced neural ordinary differential equations (Neural ODEs), which use neural networks to learn continuous-time hidden dynamics. However, standard Neural ODEs do not explicitly provide a probabilistic latent variable framework for sequential observations. To address this, \cite{rubanova2019latentode} proposed Latent ODEs, which use latent variable inference and continuous-time dynamics to model sequential data, including irregularly sampled observations. However, the latent dynamics do not directly incorporate the observed trajectory as a continuous control signal. To address this limitation, \cite{kidger2020neuralcde} introduced neural controlled differential equations (Neural CDEs), which use an interpolated observation path to continuously update the hidden state. Although these approaches model continuous-time dynamics, their hidden-state evolution is deterministic given a fixed initial state and control path. Neural stochastic differential equations (Neural SDEs) extend continuous-time neural modeling by incorporating Brownian-driven diffusion alongside neural drift functions, allowing stochastic variation in the latent dynamics \citep{tzen2019neuralsde,li2020scalable}.

Recent studies have extended neural differential equations by introducing additional mechanisms to better represent temporal dynamics. Neural CDEs typically rely on predefined interpolation methods to construct continuous observation paths, which may not provide the most suitable representation for every task. To address this limitation, \cite{jhin2023leap} proposed Learnable Path (LEAP), which learns a latent control path using neural differential equations. However, standard controlled differential equations do not explicitly distinguish the relative importance of observations. To address this, \cite{jhin2024ancde} introduced attentive neural controlled differential equations (ANCDEs), which use an attention mechanism to identify informative parts of the observed sequence. In stochastic modeling, general Neural SDEs use flexible drift and diffusion functions, but unrestricted parameterizations may lead to unstable latent dynamics. To address this issue, \cite{oh2024stable} proposed Stable Neural SDEs with three structured formulations: Neural LSDE uses additive noise, Neural LNSDE introduces state-dependent multiplicative noise, and Neural GSDE uses multiplicative terms in both drift and diffusion. These formulations provide conditions for stable stochastic dynamics. More recently, \cite{lee2026continuum} introduced Continuum Dropout, which extends dropout regularisation to neural differential equations using alternating renewal processes to reduce overfitting. These methods address different aspects of continuous-time modeling, including observation path learning, attention, stochastic stability, and regularisation.

Despite these developments, simultaneously incorporating changes in observed trajectories and regulating stochastic latent dynamics remains a modeling challenge. General Neural SDEs employ flexible drift and diffusion functions, but unconstrained parameterizations may lead to unstable latent trajectories. Although Stable Neural SDEs introduce structured formulations to address stochastic stability, they incorporate interpolated observations through learned transformations of the latent state and path values (Oh et al., 2024), rather than directly using changes in the observed path to drive latent dynamics, as in Neural CDEs. This distinction is particularly relevant to financial volatility forecasting, where abrupt changes in observed volatility require responsive latent dynamics, while insufficient restoring behavior may amplify the effects of perturbations. These considerations motivate a structured stochastic formulation that integrates direct observation path control with explicit mean reversion. To address these limitations, we propose ReC-SDE, a mean-reverting neural-controlled stochastic differential equation with a structured decomposition of the latent drift into a learnable, coordinate-wise mean-reverting term and an observation-path-controlled neural term. Unlike Stable Neural SDEs, ReC-SDE uses the derivative of the interpolated observation path to directly drive latent state evolution. The explicit mean-reverting term provides a restoring mechanism that counteracts excessive growth in the latent state, while the coordinate-wise parameterization allows different latent coordinates to exhibit different rates of mean reversion. Stochastic variation is introduced through multiplicative diffusion with a learned time-dependent scale. This formulation separates latent state regulation from observation
driven dynamics and provides a mathematical foundation for deriving
dissipativity, stochastic stability, and initial state perturbation
bounds under appropriate conditions.

Although ReC-SDE incorporates time-dependent and state-dependent stochastic variation, its diffusion structure does not explicitly represent persistent stochastic changes in the overall magnitude of latent variability. To address this limitation, we introduce HReC-SDE, a heteroskedastic, mean-reverting neural-controlled stochastic differential equation with a novel variance-augmented diffusion mechanism. Motivated by continuous-time GARCH diffusion limits \cite{nelson1990arch, brockwell2006continuous}, the proposed mechanism decouples the overall magnitude of stochastic variation from its coordinate-wise modulation by introducing a positive mean-reverting stochastic variance process and a bounded state-dependent diffusion function. This separation allows the latent diffusion scale to evolve stochastically rather than being determined solely by time and the current hidden state. The variance process evolves independently of the observation path and hidden state and is therefore interpreted as a latent stochastic scale rather than a direct estimate of market volatility. To evaluate the proposed models, we consider six daily financial volatility series from major equity indices, including the S\&P~500, Dow Jones Industrial Average (DJI), and NIFTY 50, and commodity markets covering gold, silver, and natural gas. These markets provide different volatility patterns across equity and commodity assets, allowing us to examine forecasting performance under varying market conditions. The experimental results demonstrate consistent improvements in forecasting accuracy over established Neural SDEs, neural controlled differential equations, and other competing forecasting methods. Both proposed models outperform all evaluated baselines in terms of mean squared error across the six financial volatility series and attain the best average performance ranks. HReC-SDE further demonstrates superior variance-scale forecasting performance on most of the evaluated series, while ReC-SDE maintains its point-forecast advantage across varying forecast horizons and missing-observation settings.

The main contributions of this work are summarized as follows:
\begin{itemize}
	
	\item We propose ReC-SDE, a mean-reverting neural-controlled stochastic differential equation that integrates learnable coordinate-wise mean reversion with observation-driven neural dynamics to regulate the evolution of the latent state and capture temporal fluctuations.

    \item We further propose HReC-SDE, which incorporates a novel variance-augmented diffusion mechanism that integrates a positive GARCH-inspired stochastic variance process with bounded, state-dependent diffusion to capture persistent variations in latent stochastic dynamics.
	
    \item We establish theoretical properties of both models, including finite-horizon well-posedness, strict positivity of the HReC-SDE variance process, dissipativity, and initial-state perturbation bounds. We further establish sufficient conditions for the almost-sure exponential stability of the ReC-SDE.

    \item We demonstrate consistent forecasting improvements over compared methods across six financial volatility series, with both proposed models achieving the lowest errors. Additional sensitivity analyses, component ablations, missing-observation experiments, and cross-series statistical comparisons support the effectiveness of the proposed formulations. 
	
\end{itemize}

\section{Related Work and Preliminaries}
\label{sec:related_work}

\noindent\textbf{Notations.}
Let $L$ denote the observation window length and $T_y$ be 
the forecasting horizon. For sample $i$, let
$\mathbf{X}_i=(\mathbf{x}_{i,0},\ldots,\mathbf{x}_{i,L-1})$,
where $\mathbf{x}_{i,j}\in\mathbb{R}^{d_x}$, and let
$\mathbf{Y}_i=(\mathbf{y}_{i,1},\ldots,\mathbf{y}_{i,T_y})$,
where $\mathbf{y}_{i,k}\in\mathbb{R}^{d_y}$.
Here, $d_x$ and $d_y$ denote the input and output
dimensions, respectively, and $d_z$ denotes the latent
dimension. The observations are indexed by
$t_0,\ldots,t_{L-1}$, and $X_i(t)\in\mathbb{R}^{d_x}$
denotes their continuous interpolation, with derivative
$\dot X_i(t)$. The proposed models use a natural cubic
spline interpolation. We write $\|\cdot\|$ for the Euclidean norm,
$\|\cdot\|_{\mathrm{op}}$ for the operator norm, and
$\|\cdot\|_F$ for the Frobenius norm. The stochastic
processes are defined on a filtered probability space
$(\Omega,\mathcal{F},(\mathcal{F}_t)_{t\geq t_0},
\mathbb{P})$ satisfying the usual conditions.


\noindent\textbf{Neural ODEs.}
Neural ordinary differential equations (Neural ODEs)
describe continuous time latent evolution using a neural
network to parameterize the derivative
\citep{chen2018neuralode}.
For sample $i$, let
$z_{i,t}^{(\mathrm{ODE})}\in\mathbb{R}^{d_z}$
denote the latent state. Its dynamics are given by
\begin{equation}
	\begin{aligned}
		z_{i,t}^{(\mathrm{ODE})}
		={}& z_{i,t_0}^{(\mathrm{ODE})}
		+\int_{t_0}^{t}
		a_{\theta_{\mathrm{ODE}}}
		\bigl(s,z_{i,s}^{(\mathrm{ODE})}\bigr)\,ds,\qquad
		z_{i,t_0}^{(\mathrm{ODE})}
		={}& h_{\theta_{h,\mathrm{ODE}}}
		(\mathbf{x}_{i,0}),
	\end{aligned}
\end{equation}
where
$a_{\theta_{\mathrm{ODE}}}:
[t_0,t_{L-1}]\times\mathbb{R}^{d_z}
\rightarrow\mathbb{R}^{d_z}$
is a neural vector field parameterized by
$\theta_{\mathrm{ODE}}$, and
$h_{\theta_{h,\mathrm{ODE}}}:
\mathbb{R}^{d_x}\rightarrow\mathbb{R}^{d_z}$
is an initial state encoder with parameters
$\theta_{h,\mathrm{ODE}}$.
Neural ODEs model continuous latent dynamics,
but this basic formulation does not explicitly
incorporate subsequent observations into the
evolving vector field.
Latent ODEs extend this approach through
latent variable inference for sequential observations,
including irregularly sampled data
\citep{rubanova2019latentode}.

\medskip
\noindent\textbf{Neural CDEs.}
Neural controlled differential equations (Neural CDEs)
incorporate an interpolated observation path into the
hidden state dynamics \citep{kidger2020neuralcde}.
For sample $i$, let
$z_{i,t}^{(\mathrm{CDE})}\in\mathbb{R}^{d_z}$
denote the latent state. Its evolution is defined by
\begin{equation}
	\begin{aligned}
		z_{i,t}^{(\mathrm{CDE})}
		={}& z_{i,t_0}^{(\mathrm{CDE})}
		+\int_{t_0}^{t}
		G_{\theta_{\mathrm{CDE}}}
		\bigl(s,z_{i,s}^{(\mathrm{CDE})}\bigr)
		\,dX_i(s),\qquad
		z_{i,t_0}^{(\mathrm{CDE})}
		={}& h_{\theta_{h,\mathrm{CDE}}}
		(\mathbf{x}_{i,0}),
	\end{aligned}
\end{equation}
where
$G_{\theta_{\mathrm{CDE}}}:
[t_0,t_{L-1}]\times\mathbb{R}^{d_z}
\rightarrow\mathbb{R}^{d_z\times d_x}$
is a neural controlled vector field, and
$h_{\theta_{h,\mathrm{CDE}}}:
\mathbb{R}^{d_x}\rightarrow\mathbb{R}^{d_z}$
is an initial state encoder.
The corresponding trainable parameters are
$\theta_{\mathrm{CDE}}$ and
$\theta_{h,\mathrm{CDE}}$, respectively. For a continuously differentiable control path,
the dynamics can equivalently be written as
\begin{equation}
	\frac{d z_{i,t}^{(\mathrm{CDE})}}{dt}
	=
	G_{\theta_{\mathrm{CDE}}}
	\bigl(t,z_{i,t}^{(\mathrm{CDE})}\bigr)
	\dot X_i(t).
\end{equation}
Thus, Neural CDEs allow changes in the observed
trajectory to influence the latent state throughout
the integration interval. However, the dynamics
remain deterministic for a fixed initial state
and control path.

\medskip
\noindent\textbf{Neural SDEs.}
Neural stochastic differential equations (Neural SDEs)
extend continuous time latent dynamics by introducing
Brownian driven stochastic variation
\citep{tzen2019neuralsde,li2020scalable,
	kidger2021neuralsdegan}.
For sample $i$, let
$z_{i,t}^{(\mathrm{SDE})}\in\mathbb{R}^{d_z}$
denote the latent stochastic state. Its evolution
is described by the It\^o SDE
\begin{equation}
	z_{i,t}^{(\mathrm{SDE})}
	= z_{i,t_0}^{(\mathrm{SDE})}
	+\int_{t_0}^{t} b_{\theta_{\mathrm{SDE}}}
	(s,z_{i,s}^{(\mathrm{SDE})})\,ds
	+\int_{t_0}^{t} \Sigma_{\theta_{\mathrm{SDE}}}
	(s,z_{i,s}^{(\mathrm{SDE})})\,dW_{i,s}^{(\mathrm{SDE})},
	\qquad
	z_{i,t_0}^{(\mathrm{SDE})}
	=h_{\theta_{h,\mathrm{SDE}}}(\mathbf{x}_{i,0}).
\end{equation}
where
$b_{\theta_{\mathrm{SDE}}}:
[t_0,t_{L-1}]\times\mathbb{R}^{d_z}
\rightarrow\mathbb{R}^{d_z}$
and
$\Sigma_{\theta_{\mathrm{SDE}}}:
[t_0,t_{L-1}]\times\mathbb{R}^{d_z}
\rightarrow\mathbb{R}^{d_z\times d_z}$
are the neural drift and diffusion functions,
respectively.
Here, $W_{i,t}^{(\mathrm{SDE})}$ is a standard
$d_z$ dimensional Brownian motion, and
$h_{\theta_{h,\mathrm{SDE}}}:
\mathbb{R}^{d_x}\rightarrow\mathbb{R}^{d_z}$
is the initial state encoder.
The parameters of the drift and diffusion are
collected in $\theta_{\mathrm{SDE}}$, while
$\theta_{h,\mathrm{SDE}}$ denotes the encoder parameters. The drift determines the systematic evolution
of the latent state, while the diffusion specifies
how stochastic perturbations enter the dynamics.
Neural SDEs therefore represent stochastic
continuous time latent evolution.

\medskip
\noindent\textbf{Linear Noise Neural SDEs.}
To introduce additional structure into stochastic
latent dynamics, \citet{oh2024stable} proposed
Neural Linear Noise SDEs (Neural LNSDEs), which
use state dependent multiplicative diffusion.
For sample $i$, let
$z_{i,t}^{(\mathrm{LNSDE})}\in\mathbb{R}^{d_z}$
denote the latent state. Its dynamics are given by
\begin{equation}
	\begin{aligned}
		d z_{i,t}^{(\mathrm{LNSDE})}
		={}& b_{\theta_{\mathrm{LN}}}
		(t,z_{i,t}^{(\mathrm{LNSDE})})\,dt
		&+\operatorname{diag}
		(z_{i,t}^{(\mathrm{LNSDE})})
		\sigma_{\theta_{\sigma,\mathrm{LN}}}(t)
		\,dW_{i,t}^{(\mathrm{LNSDE})},
	\end{aligned}
\end{equation}
with the initial condition
$z_{i,t_0}^{(\mathrm{LNSDE})}
=h_{\theta_{h,\mathrm{LN}}}(\mathbf{x}_{i,0})$.
Here, $b_{\theta_{\mathrm{LN}}}$ denotes the
neural drift, and
$\sigma_{\theta_{\sigma,\mathrm{LN}}}(t)
\in\mathbb{R}^{d_z\times d_z}$
is a learned time dependent diffusion coefficient.
The expression uses a matrix representation of
linear multiplicative noise, where each row of
the diffusion matrix is scaled by the corresponding
latent state coordinate.
The process $W_{i,t}^{(\mathrm{LNSDE})}$
is a standard $d_z$ dimensional Brownian motion,
and $h_{\theta_{h,\mathrm{LN}}}$ is the
initial state encoder.

To incorporate sequential observations,
\citet{oh2024stable} further introduced a neural
transformation that combines the current latent
state with the interpolated observation path:
\begin{equation}
	\bar z_{i,t}^{(\mathrm{LNSDE})}
	=
	\zeta_{\theta_\zeta}
	\bigl(t,z_{i,t}^{(\mathrm{LNSDE})},X_i(t)\bigr),
\end{equation}
where
$\zeta_{\theta_\zeta}:
[t_0,t_{L-1}]\times\mathbb{R}^{d_z}
\times\mathbb{R}^{d_x}
\rightarrow\mathbb{R}^{d_z}$
is a neural network parameterized by
$\theta_\zeta$.
The transformed state
$\bar z_{i,t}^{(\mathrm{LNSDE})}$
is used in the drift by replacing
$b_{\theta_{\mathrm{LN}}}
(t,z_{i,t}^{(\mathrm{LNSDE})})$
with
$b_{\theta_{\mathrm{LN}}}
(t,\bar z_{i,t}^{(\mathrm{LNSDE})})$,
while the diffusion retains its
state multiplicative form.
This allows the observed trajectory to influence
the drift through a nonlinear transformation
of the path values.
The same observation conditioning mechanism
is also considered for Neural LSDEs and Neural GSDEs
\citep{oh2024stable}.

\medskip
\noindent\textbf{GARCH Diffusion Limit.}
Nelson \citep{nelson1990arch} established that
discrete time ARCH type variance models can admit
continuous time diffusion approximations under
suitable conditions. For a GARCH(1,1) model,
the conditional variance follows
\[
q_{i,j+1}
=\omega+\alpha e_{i,j}^{2}+\beta q_{i,j},
\]
where $q_{i,j}$ is the conditional variance,
$e_{i,j}$ is the return innovation, and
$\omega$, $\alpha$, and $\beta$ are model
parameters. Under appropriate parameter scaling,
a corresponding diffusion limit formulation is
\begin{equation}
	dS_{i,t}^{(\mathrm{N})}
	=\vartheta_{\mathrm{N}}
	(\gamma_{\mathrm{N}}-S_{i,t}^{(\mathrm{N})})\,dt
	+\rho_{\mathrm{N}}S_{i,t}^{(\mathrm{N})}
	\,dW_{i,t}^{(\mathrm{N})},
\end{equation}
with $S_{i,t_0}^{(\mathrm{N})}>0$, where
$\vartheta_{\mathrm{N}}>0$ is the mean-reversion
rate, $\gamma_{\mathrm{N}}>0$ is the long run
variance level, $\rho_{\mathrm{N}}>0$ is the
diffusion coefficient, and
$W_{i,t}^{(\mathrm{N})}$ is a scalar Brownian motion.
This formulation motivates the stochastic variance
process used to scale latent diffusion in HReC-SDE.

\section{Methodology}
\label{sec:method}

\subsection{Problem Formulation}
\label{subsec:input_control}

Given an observed financial volatility window
$\mathbf X_i$, the objective is to predict the
subsequent $T_y$ volatility values $\mathbf Y_i$.
The observation times are normalized to an equally
spaced grid on $[0,1]$. Both proposed models use the
natural cubic spline $X_i(t)$ and its derivative
$\dot X_i(t)$ to incorporate historical observations
into continuous time latent dynamics.

Each model initializes its latent state from the first
observation through a learned affine map and evolves
the state over the observed interval
$[t_0,t_{L-1}]$. The final $T_y$ latent states are
mapped to future volatility predictions through a
model specific affine decoder whose parameters are
shared across forecast positions. Thus, the SDE is
not integrated beyond the observed interval. Both models incorporate coordinate wise mean
reversion. Let $\mathsf M\in\{\mathrm R,\mathrm H\}$
denote ReC-SDE and HReC-SDE, respectively.
The corresponding mean-reversion vector is
parameterized as
\begin{equation*}
	\boldsymbol{\alpha}_{\mathsf M}
	=
	\softplus\!\left(
	\widetilde{\boldsymbol{\alpha}}_{\mathsf M}
	\right)
	+\varepsilon_{\alpha}\mathbf 1_{d_z},
\end{equation*}
where $\widetilde{\boldsymbol{\alpha}}_{\mathsf M}
\in\R^{d_z}$ is a trainable vector,
$\mathbf 1_{d_z}\in\R^{d_z}$ denotes the vector
whose components are all equal to one, and
$\varepsilon_{\alpha}>0$ ensures strictly positive
mean-reversion coefficients. The softplus function is applied
componentwise. The two models use separate
mean-reversion parameters.

\begin{center}
	\includegraphics[width=0.98\linewidth]{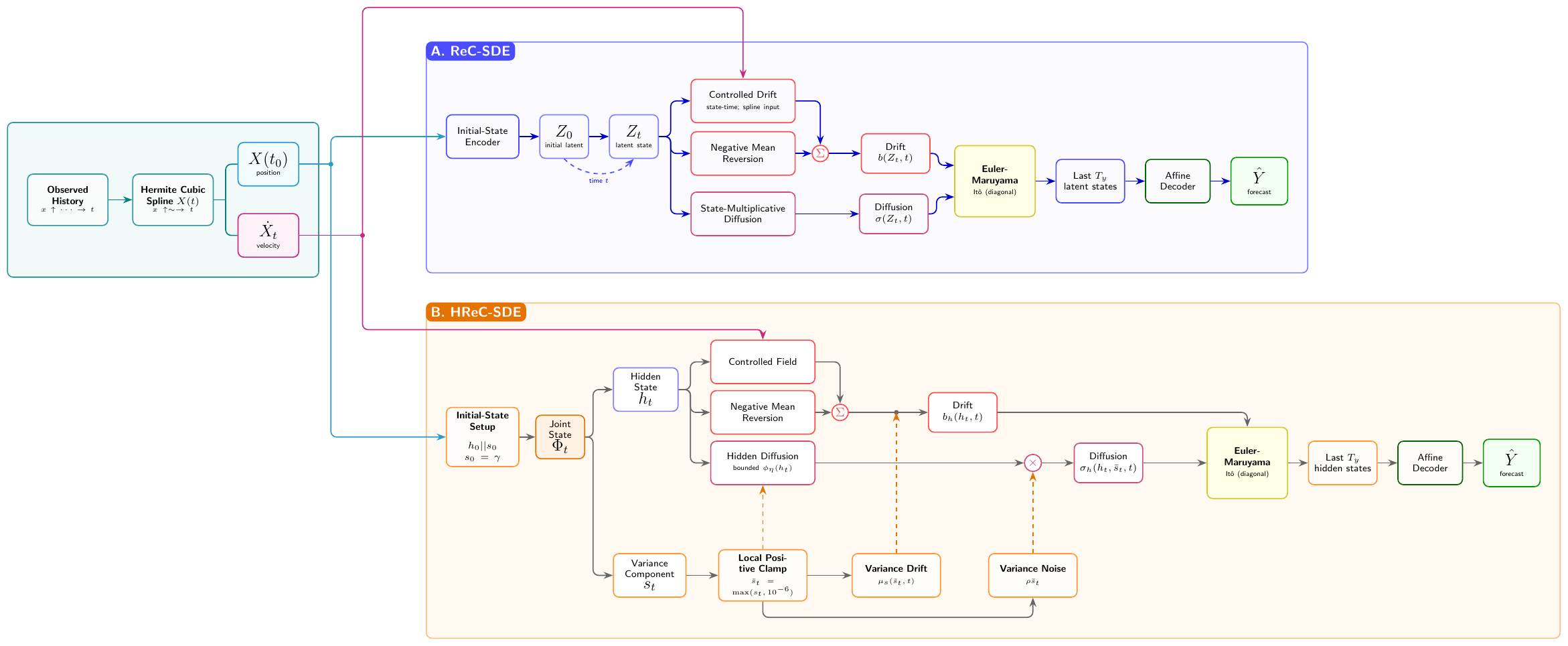}
	\captionof{figure}{Architectural overview of ReC-SDE and HReC-SDE.}
	\label{fig:architecture}
\end{center}

\subsection{Mean-Reverting Neural Controlled Stochastic Differential Equation}
\label{subsec:recsde}

Financial volatility often exhibits alternating periods of high and low variability, with sudden changes in its magnitude. A forecasting model should therefore respond to
changes in the observed volatility trajectory while
regulating the evolution of its latent representation.
To address these requirements, we introduce ReC-SDE,
which combines observation controlled neural dynamics
with explicit coordinate wise mean reversion and
state dependent stochastic diffusion.

Let $Z_{i,t}\in\R^{d_z}$ denote the ReC-SDE latent
state, initialized from the first observation through
a learned affine encoder:
\begin{equation*}
	Z_{i,t_0}
	=
	h_{\theta_{h,\mathrm R}}(\mathbf x_{i,0}),
\end{equation*}
where $\theta_{h,\mathrm R}$ denotes the encoder
parameters. The latent state evolves according to
the It\^o SDE
\begin{equation}
	\dd Z_{i,t}
	=
	\left[
	-\boldsymbol{\alpha}_{\mathrm R}\odot Z_{i,t}
	+g_{\theta_{\mathrm R}}(t,Z_{i,t})\dot X_i(t)
	\right]\dd t
	+\diag\!\left[
	\boldsymbol{\sigma}_{\xi}(t)\odot Z_{i,t}
	\right]\dd W_{i,t}.
	\label{eq:ReC-SDE}
\end{equation}
Here, $W_{i,t}$ is a standard $d_z$ dimensional
Brownian motion, $\odot$ denotes the Hadamard
product, and $\diag(v)$ denotes the diagonal
matrix formed from vector $v$.

The drift contains two components with distinct
roles. The mean-reverting term
$-\boldsymbol{\alpha}_{\mathrm R}\odot Z_{i,t}$
provides a restoring force toward the origin of
the latent space, while the controlled neural term
$g_{\theta_{\mathrm R}}(t,Z_{i,t})\dot X_i(t)$
allows changes in the observed volatility path
to influence latent state evolution. In particular,
the neural map
$g_{\theta_{\mathrm R}}(t,z)\in\R^{d_z\times d_x}$
is parameterized using LipSwish activations
and spectral normalization on its linear layers,
with trainable parameters $\theta_{\mathrm R}$.
The explicit restoring component satisfies
\begin{equation*}
	\left\langle
	-\boldsymbol{\alpha}_{\mathrm R}\odot z,z
	\right\rangle
	\leq
	-\varepsilon_{\alpha}\norm{z}^{2},
	\qquad z\in\R^{d_z}.
\end{equation*}
This inequality describes the contribution of
mean reversion; stability of the complete stochastic
system additionally depends on the controlled drift
and diffusion, as examined in the theoretical analysis.

Besides systematic latent state evolution,
financial volatility forecasting requires the model
to account for stochastic variation. ReC-SDE introduces
this variation through coordinate wise multiplicative
diffusion, where the magnitude of each diffusion
coordinate depends on both the latent state and
a learned time dependent scale
$\boldsymbol{\sigma}_{\xi}(t)$.
Let $\xi$ collect the diffusion module parameters,
including the trainable scalar $\widetilde a_\xi$
and the network $q_\xi$. Define
\begin{equation*}
	a_\xi=\softplus(\widetilde a_\xi),
	\qquad
	u_\xi(t)=1-\exp(-a_\xi t).
\end{equation*}
The diffusion scale is parameterized as
\begin{equation}
	\boldsymbol{\sigma}_{\xi}(t)
	=
	q_\xi(u_\xi(t))
	+\varepsilon_{\sigma}\mathbf 1_{d_z},
	\qquad
	\varepsilon_{\sigma}>0,
	\label{eq:rec_sigma_code}
\end{equation}
where $q_\xi$ maps the scalar time feature
to $\R^{d_z}$ through an affine time feature
layer followed by a diffusion MLP.

The network output is not constrained to be
positive, so individual coordinates of
$\boldsymbol{\sigma}_{\xi}(t)$ may have either
sign. The corresponding instantaneous covariance
rate is
\begin{equation*}
	\mathbf C_{\mathrm R}(t,Z_{i,t})
	=
	\diag\!\left[
	\boldsymbol{\sigma}_{\xi}^{\,2}(t)
	\odot Z_{i,t}^{\,2}
	\right],
\end{equation*}
where the squares are applied componentwise.
Thus, the covariance depends on the squared
diffusion coefficients, while the multiplicative
structure allows the stochastic variation to
depend on the current latent state.

Although this formulation provides time dependent
and state dependent diffusion, it does not include
a separately evolving stochastic variance factor
that modulates the overall diffusion scale.
This motivates the heteroskedastic extension
introduced in the following subsection.

\subsection{Heteroskedastic Mean-Reverting Neural Controlled Stochastic Differential Equation}
\label{subsec:hrecsde}

Although ReC-SDE incorporates time dependent and
state dependent diffusion, it does not explicitly
represent stochastic changes in the overall latent
diffusion scale through a separate variance process.
Financial volatility frequently exhibits persistent
periods of elevated or reduced variability, motivating
the investigation of an additional stochastic mechanism
for regulating latent variation. To examine this
feature, we introduce HReC-SDE, which retains the
controlled mean-reverting drift of ReC-SDE and
incorporates a positive stochastic variance process
that modulates the hidden state diffusion.

The model uses an augmented state
\begin{equation*}
	\Phi_{i,t}=(H_{i,t},S_{i,t}),
\end{equation*}
where $H_{i,t}\in\R^{d_z}$ denotes the hidden
state and $S_{i,t}$ is a scalar latent variance
factor. The initial conditions are
\begin{equation}
	H_{i,t_0}
	=
	h_{\theta_{h,\mathrm H}}(\mathbf x_{i,0}),
	\qquad
	S_{i,t_0}=\gamma,
	\label{eq:hrecsde_initial}
\end{equation}
where $h_{\theta_{h,\mathrm H}}$ is a learned
affine encoder with parameters
$\theta_{h,\mathrm H}$.
The augmented stochastic dynamics are defined by
\begin{align}
	\dd H_{i,t}
	&=
	\left[
	-\boldsymbol{\alpha}_{\mathrm H}\odot H_{i,t}
	+f_{\theta_{\mathrm H}}(H_{i,t})\dot X_i(t)
	\right]\dd t
	+\diag\!\left[
	\sqrt{S_{i,t}}\,
	\boldsymbol{\phi}_{\eta}(H_{i,t})
	\right]\dd W_{i,t}^{(h)},
	\label{eq:hrecsde_hidden}\\
	\dd S_{i,t}
	&=
	\vartheta(\gamma-S_{i,t})\dd t
	+\rho S_{i,t}\dd W_{i,t}^{(s)}.
	\label{eq:hrecsde_variance}
\end{align}
Here, $W_{i,t}^{(h)}$ is a standard
$d_z$ dimensional Brownian motion and
$W_{i,t}^{(s)}$ is a standard scalar Brownian
motion. The two Brownian motions are independent.

The hidden state drift follows the same structural
principle as ReC-SDE. The coordinate wise
mean-reverting term regulates the latent state,
while the controlled neural term incorporates
changes in the observed volatility trajectory.
The map
$f_{\theta_{\mathrm H}}(H)\in\R^{d_z\times d_x}$
is implemented as a spectrally normalized
LipSwish MLP with trainable parameters
$\theta_{\mathrm H}$.

The variance process introduces stochastic changes
in the latent diffusion scale. Its mean-reverting
drift $\vartheta(\gamma-S_{i,t})$ encourages the
process to return toward the positive level $\gamma$,
while the multiplicative diffusion coefficient
$\rho S_{i,t}$ determines the magnitude of its
stochastic fluctuations. To ensure positive
parameters, we use
\begin{equation*}
	\vartheta
	=\softplus(\widetilde\vartheta)
	+\varepsilon_{\vartheta},
	\quad
	\gamma
	=\softplus(\widetilde\gamma)
	+\varepsilon_{\gamma},
	\quad
	\rho
	=\softplus(\widetilde\rho)
	+\varepsilon_{\rho},
\end{equation*}
where $\widetilde\vartheta$,
$\widetilde\gamma$, and $\widetilde\rho$
are unconstrained trainable scalars, and
$\varepsilon_{\vartheta},
\varepsilon_{\gamma},\varepsilon_{\rho}>0$
are fixed constants. This formulation allows
the variance factor to evolve stochastically
while maintaining a positive mean-reversion level.

The stochastic variation supplied by $S_{i,t}$
is transmitted to the hidden state through the
diffusion modulation map
$\boldsymbol{\phi}_{\eta}(H)\in\R^{d_z}$.
This map is implemented as a two layer
spectrally normalized network with a $\tanh$
activation after each linear layer, so its
output coordinates lie in $[-1,1]$.
Its trainable parameters are denoted by $\eta$.
Conditional on $(H_{i,t},S_{i,t})$, the
instantaneous covariance rate of the hidden state
diffusion is
\begin{equation*}
	\mathbf C_{\mathrm H}(H_{i,t},S_{i,t})
	=
	S_{i,t}
	\diag\!\left[
	\boldsymbol{\phi}_{\eta}^{\,2}(H_{i,t})
	\right].
\end{equation*}
Thus, $S_{i,t}$ supplies a common stochastic
scale, while
$\boldsymbol{\phi}_{\eta}(H_{i,t})$
determines how this scale affects individual
hidden coordinates.

Unlike observation dependent GARCH recursions,
the variance process in
Eq.~\eqref{eq:hrecsde_variance} evolves without
direct dependence on the observed volatility
path or hidden state. Observation dependence
enters the hidden state dynamics through the
controlled drift and the state dependent
diffusion modulation. Consequently,
$S_{i,t}$ is interpreted as a latent
stochastic scale rather than a direct
estimate of observed market volatility
or an identified market regime.

For the subsequent theoretical analysis,
$r_{\mathrm R}(t,z)$ and
$\mathbf\Sigma_{\mathrm R}(t,z)$ denote
the drift and diffusion coefficients in
Eq.~\eqref{eq:ReC-SDE}. Similarly,
$r_{\mathrm H}(t,h)$ and
$\mathbf\Sigma_{\mathrm H}(h,s)$ denote
the hidden state coefficients in
Eq.~\eqref{eq:hrecsde_hidden}, while
$r_{\mathrm S}(s)$ denotes the variance
drift in Eq.~\eqref{eq:hrecsde_variance}.
Dependence on the fixed control path is
suppressed in this notation.
The augmented HReC-SDE drift is
\begin{equation*}
	b_{\mathrm H}(t,(h,s))
	=
	\bigl(
	r_{\mathrm H}(t,h),r_{\mathrm S}(s)
	\bigr)^\top.
\end{equation*}
The two models are trained separately
and do not share learned parameters.

\subsection{Forecast Decoder and Learning Objective}
\label{subsec:learning_objective}

After evolving the latent states over the observed
interval, both models generate future volatility
predictions using a model specific affine decoder.
Let $\mathsf M\in\{\mathrm R,\mathrm H\}$ denote
the selected model, and define
\[
U^{(\mathrm R)}_{i,t}=Z_{i,t},
\qquad
U^{(\mathrm H)}_{i,t}=H_{i,t}.
\]
For $T_y\leq L$, the final $T_y$ latent states
are used to predict the subsequent $T_y$
volatility values. The decoder is defined as
\[
\mathcal D_{\psi_{\mathsf M}}(u)
=
A_{\psi_{\mathsf M}}u+c_{\psi_{\mathsf M}},
\]
where $A_{\psi_{\mathsf M}}\in\R^{d_y\times d_z}$
and $c_{\psi_{\mathsf M}}\in\R^{d_y}$ are
trainable parameters, collectively denoted by
$\psi_{\mathsf M}$. The decoder parameters
are shared across forecast positions within
each model but are not shared between ReC-SDE
and HReC-SDE. Defining
$\nu_k=L-T_y+k-1$ for $k=1,\ldots,T_y$,
the forecast at position $k$ is
\begin{equation}
	\widehat{\mathbf y}_{i,k}
	=
	\mathcal D_{\psi_{\mathsf M}}
	\left(U^{(\mathsf M)}_{i,t_{\nu_k}}\right).
	\label{eq:horizon_decoder}
\end{equation}
Thus, the forecasts are obtained directly
from the encoded historical states without
integrating the SDE over the prediction
horizon. For HReC-SDE, the variance factor
$S_{i,t}$ is not supplied directly to the
decoder; its influence on the predictions
occurs through the hidden state trajectory
$H_{i,t}$.

Both models are trained by minimizing the
expected trajectory mean squared error.
Let $\Theta$ denote the complete collection
of trainable parameters of the selected model,
and let $\mathcal W_i$ collect the Brownian
paths driving its stochastic dynamics.
The learning objective is
\begin{equation}
	\mathcal L(\Theta)
	=
	\frac{1}{N_{\mathrm{tr}}T_y d_y}
	\sum_{i=1}^{N_{\mathrm{tr}}}
	\sum_{k=1}^{T_y}
	\E_{\mathcal W_i}
	\left[
	\norm{
		\widehat{\mathbf y}_{i,k}(\mathcal W_i)
		-\mathbf y_{i,k}
	}^{2}
	\right],
	\label{eq:expected_training_objective}
\end{equation}
where $N_{\mathrm{tr}}$ denotes the number
of training windows, and the expectation
is taken over Brownia path randomness
for fixed input and target observations.
During training, this expectation is
approximated using one Brownian realization
per forward pass.

Although stochastic latent dynamics generate
variation in the forecasts, the MSE objective
does not explicitly optimize the predictive
distribution. For a fixed target vector $y$
and any square integrable random forecast
$\widehat Y$, the expected squared error
satisfies
\[
\E\norm{\widehat Y-y}^{2}
=
\norm{\E[\widehat Y]-y}^{2}
+
\Tr\!\left(
\operatorname{Cov}(\widehat Y)
\right),
\]
where the expectation and covariance are
taken over Brownian path randomness.
Consequently, the expected MSE penalizes
both the squared error of the mean prediction
and the variability of stochastic forecasts.
While Brownian sampling introduces stochastic
variation into the latent representation,
this objective does not establish calibration
of the resulting predictive distribution.

The latent SDEs are integrated numerically
using the Euler Maruyama method. Since this
discretization does not necessarily preserve
the positivity of the HReC-SDE variance
process, the implementation uses
\begin{equation}
	S^{\mathrm{num}}_{i,t}
	=
	\max\!\left(
	S_{i,t},\varepsilon_{\mathrm{num}}
	\right),
	\qquad
	\varepsilon_{\mathrm{num}}>0,
	\label{eq:hrec_numerical_floor}
\end{equation}
when evaluating the variance drift and diffusion
coefficients, as well as the square root term
in the hidden state diffusion. This safeguard
is applied during numerical integration and
does not modify the continuous time SDE.
The positivity result established in
Proposition~\ref{prop:hrec_variance_positive}
concerns the continuous time variance process
and does not guarantee positivity of an
unclamped Euler Maruyama approximation.
\begin{algorithm}[htbp]
	\caption{Training Algorithm for ReC-SDE and HReC-SDE}
	\label{alg:ReC-SDE}
	\small
	
	\noindent
	\textbf{Follow $\blacklozenge$ for ReC-SDE,
		$\blacktriangle$ for HReC-SDE; unmarked lines are shared.}
	
	\begin{algorithmic}[1]
		\STATE \textbf{Input:}
		training loader $\mathcal D_{\mathrm{tr}}$, optional validation loader
		$\mathcal D_{\mathrm{val}}$, model
		$\mathsf M\in\{\text{ReC-SDE},\text{HReC-SDE}\}$,
		epoch budget $E$, patience $P$, and AdamW hyperparameters.
		
		\STATE \textbf{Output:} selected checkpoint parameters $\Theta^{*}$.
		
		\STATE Initialize the model parameters and AdamW optimizer.
		
		\FOR{$e=1,\ldots,E$}
		\FOR{each minibatch $(\mathbf X,\mathbf Y)\subset\mathcal D_{\mathrm{tr}}$}
		\STATE Construct the natural cubic spline coefficients on the normalized observation grid and evaluate the control path $X_i(t)$ and its derivative $\dot X_i(t)$ as required by the SDE function.
		
		\STATE $\blacklozenge$ Initialize
		$Z_{i,t_0}=h_{\theta_{h,\mathrm R}}(\mathbf x_{i,0})$ and solve
		Eq.~\eqref{eq:ReC-SDE} at the observed grid points with Euler Maruyama.
		
		\STATE $\blacklozenge$ Apply the ReC-SDE affine decoder to the final
		$T_y$ latent states using Eq.~\eqref{eq:horizon_decoder}.
		
		\STATE $\blacktriangle$ Initialize
		$H_{i,t_0}=h_{\theta_{h,\mathrm H}}(\mathbf x_{i,0})$ and
		$S_{i,t_0}=\gamma$.
		
		\STATE $\blacktriangle$ Jointly solve
		Eqs.~\eqref{eq:hrecsde_hidden}-\eqref{eq:hrecsde_variance} at the observed grid points with Euler Maruyama; use the numerical floor in Eq.~\eqref{eq:hrec_numerical_floor} whenever the HReC-SDE drift or diffusion evaluates the variance coordinate.
		
		\STATE $\blacktriangle$ Remove the variance coordinate and apply the
		HReC-SDE affine decoder to the final $T_y$ hidden states.
		
		\STATE Compute the single Brownian realization trajectory MSE corresponding to Eq.~\eqref{eq:expected_training_objective}.
		
		\STATE Set gradients to zero, backpropagate, clip the gradient norm when the configured threshold is positive, and take one AdamW step.
		
		\STATE Project every parameter of the proposed model's SDE function module to $[-0.1,0.1]$; the encoder and decoder are not projected.
		\ENDFOR
		
		\STATE If a validation loader is present, evaluate validation loss and retain the checkpoint with the lowest validation loss; otherwise retain the checkpoint with the lowest training loss.
		
		\STATE If $P>0$, stop when the monitored loss has failed to improve for $P$ consecutive epochs.
		\ENDFOR
		
		\STATE Load the selected checkpoint $\Theta^{*}$.
	\end{algorithmic}
\end{algorithm}

\section{Theoretical Analysis}
\label{sec:theory}

This section establishes theoretical properties of
ReC-SDE and HReC-SDE under stated regularity
conditions. The results concern the continuous time
formulations and provide sufficient conditions for
well-posedness, positivity, dissipativity, and
stability rather than unconditional guarantees for
trained models. Detailed proofs are provided in
Appendix~\ref{sec:supplementary}.

Throughout the analysis, the sample index $i$ is
suppressed, and $X$, $Z$, $H$, $S$, $W$, $W^{(h)}$,
and $W^{(s)}$ refer to a fixed input window.
The interpolated control path $X$ is treated
as fixed when taking expectations over Brownian
randomness. When comparing two solutions,
$\epsilon_0\in L^2(\Omega;\R^{d_z})$ denotes an
$\mathcal F_{t_0}$ measurable perturbation of
the initial latent state.

For ReC-SDE, let $r_{\mathrm R}(t,z)$ and
$\mathbf\Sigma_{\mathrm R}(t,z)$ denote the
drift and diffusion coefficients in
Eq.~\eqref{eq:ReC-SDE}, respectively.
Similarly, $r_{\mathrm H}(t,h)$ and
$\mathbf\Sigma_{\mathrm H}(h,s)$ denote the
hidden state coefficients in
Eq.~\eqref{eq:hrecsde_hidden}, while
$r_{\mathrm S}(s)$ denotes the variance drift
in Eq.~\eqref{eq:hrecsde_variance}.
Dependence on the fixed control path is
suppressed in this notation. The augmented
HReC-SDE drift is defined as
\begin{equation*}
	b_{\mathrm H}(t,(h,s))
	=
	\begin{pmatrix}
		r_{\mathrm H}(t,h)\\
		r_{\mathrm S}(s)
	\end{pmatrix}.
\end{equation*}

\begin{assumption}[Regularity of the data path]
	\label{ass:data_path}
	
	Fix a finite interval $[t_0,T]$. The interpolated
	control path
	$X:[t_0,T]\rightarrow\R^{d_x}$
	is continuously differentiable, and there
	exists a finite constant $M>0$ such that
	\[
	\norm{\dot X(t)}\leq M,
	\qquad t\in[t_0,T].
	\]
\end{assumption}

\begin{assumption}[Regularity of the ReC-SDE coefficients]
	\label{ass:rec_regular}
	
	For every finite interval $[t_0,T]$, the map
	$g_{\theta_{\mathrm R}}(t,\cdot):
	\R^{d_z}\rightarrow\R^{d_z\times d_x}$
	is Borel measurable in $t$, globally Lipschitz
	in the latent state uniformly in $t$, and
	has at most linear growth. Specifically,
	there exist finite constants
	$L_g^{\mathrm R},K_g^{\mathrm R}>0$
	such that
\[
\norm{g_{\theta_{\mathrm R}}(t,x)-g_{\theta_{\mathrm R}}(t,y)}_{\mathrm{op}}
\leq L_g^{\mathrm R}\norm{x-y},
\qquad
\norm{g_{\theta_{\mathrm R}}(t,x)}_{\mathrm{op}}
\leq K_g^{\mathrm R}(1+\norm{x}).
\] 
for all $x,y\in\R^{d_z}$ and
	$t\in[t_0,T]$.
	
	The diffusion scale
	$\boldsymbol{\sigma}_{\xi}(t)$
	in Eq.~\eqref{eq:rec_sigma_code}
	is continuous in time and satisfies
	\[
	K_\sigma(T)
	:=
	\sup_{t_0\leq t\leq T}
	\norm{\boldsymbol{\sigma}_{\xi}(t)}_\infty
	<\infty,
	\]
	where
	$\norm{v}_\infty
	=\max_{1\leq j\leq d_z}|v_j|$
	for $v\in\R^{d_z}$.
	
	Every coordinate of
	$\boldsymbol{\alpha}_{\mathrm R}$
	is finite and strictly positive. Define
	\[
	\alpha_{\mathrm R,\min}
	:=
	\min_{1\leq j\leq d_z}
	\alpha_{\mathrm R,j}>0.
	\]
	The initial state $Z_{t_0}$ is
	$\mathcal F_{t_0}$ measurable and belongs
	to $L^2(\Omega;\R^{d_z})$.
\end{assumption}

\begin{assumption}[Regularity of the HReC-SDE coefficients]
	\label{ass:hrec_regular}
	
	The controlled map
	$f_{\theta_{\mathrm H}}:
	\R^{d_z}\rightarrow\R^{d_z\times d_x}$
	is globally Lipschitz and has at most
	linear growth. Thus, there exist finite
	constants $L_f^{\mathrm H},K_f^{\mathrm H}>0$
	such that
	\[
	\norm{
		f_{\theta_{\mathrm H}}(h)
		-
		f_{\theta_{\mathrm H}}(\widetilde h)
	}_{\mathrm{op}}
	\leq
	L_f^{\mathrm H}
	\norm{h-\widetilde h}
	\]
	and
	\[
	\norm{
		f_{\theta_{\mathrm H}}(h)
	}_{\mathrm{op}}
	\leq
	K_f^{\mathrm H}(1+\norm{h})
	\]
	for all $h,\widetilde h\in\R^{d_z}$.
	
	The diffusion modulation
	$\boldsymbol{\phi}_{\eta}:
	\R^{d_z}\rightarrow\R^{d_z}$
	is globally Lipschitz and bounded.
	For finite constants $L_\phi,K_\phi>0$,
\[
\norm{\boldsymbol{\phi}_{\eta}(h)-\boldsymbol{\phi}_{\eta}(\widetilde h)}
\leq L_\phi\norm{h-\widetilde h},
\qquad
\norm{\boldsymbol{\phi}_{\eta}(h)} \leq K_\phi.
\]
	for all $h,\widetilde h\in\R^{d_z}$.
	Since the implemented diffusion network
	has coordinate wise $\tanh$ outputs,
	one may take $K_\phi=\sqrt{d_z}$.
	
	Every coordinate of
	$\boldsymbol{\alpha}_{\mathrm H}$
	is finite and strictly positive. Define
	\[
	\alpha_{\mathrm H,\min}
	:=
	\min_{1\leq j\leq d_z}
	\alpha_{\mathrm H,j}>0.
	\]
	
	The variance parameters in
	Eq.~\eqref{eq:hrecsde_variance}
	satisfy
	$\vartheta>0$, $\gamma>0$, and $\rho>0$.
	The variance process is initialized at
	$S_{t_0}=\gamma$, while the hidden initial
	state $H_{t_0}$ is
	$\mathcal F_{t_0}$ measurable and belongs
	to $L^2(\Omega;\R^{d_z})$.
	The Brownian motions $W^{(h)}$ and
	$W^{(s)}$ are independent, as specified
	in the model formulation. Their joint
	process is therefore a standard
	$(d_z+1)$ dimensional Brownian motion
	with respect to the underlying filtration.
\end{assumption}

\begin{assumption}[Controlled dissipativity]
	\label{ass:controlled_dissipativity}
	
	For every finite interval $[t_0,T]$
	considered in Assumption~\ref{ass:data_path},
	suppose there exist finite nonnegative constants
	$C_{g,\mathrm R}$, $C_{0,\mathrm R}$,
	$C_{f,\mathrm H}$, and $C_{0,\mathrm H}$
	such that
	\[
	\left\langle g_{\theta_{\mathrm R}}(t,z)\dot X(t),z\right\rangle
	\leq C_{g,\mathrm R}\norm{z}^{2}+C_{0,\mathrm R},
	\qquad
	\left\langle f_{\theta_{\mathrm H}}(h)\dot X(t),h\right\rangle
	\leq C_{f,\mathrm H}\norm{h}^{2}+C_{0,\mathrm H}.
	\]
	for all $t\in[t_0,T]$ and
	$z,h\in\R^{d_z}$.
	
	This assumption is used to establish
	dissipativity and is not required for
	finite horizon existence and uniqueness.
\end{assumption}

\begin{proposition}[Strict positivity of the HReC-SDE variance process]
	\label{prop:hrec_variance_positive}
	
	Under Assumption~\ref{ass:hrec_regular},
	the scalar SDE in
	Eq.~\eqref{eq:hrecsde_variance}
	admits a unique strong solution satisfying
	\[
	S_t>0
	\qquad
	\text{for all finite }t\geq t_0
	\text{ simultaneously, a.s.}
	\]
	Thus, strict positivity follows from
	the continuous time variance dynamics
	rather than an additional positivity assumption.
\end{proposition}

For a variance path on $[t_0,T]$, define
\[
S_{\min,T}
:=
\min_{t_0\leq u\leq T}S_u,
\qquad
S_{\max,T}
:=
\max_{t_0\leq u\leq T}S_u.
\]
By Proposition~\ref{prop:hrec_variance_positive}
and continuity of the variance process,
\[
0<S_{\min,T}
\leq S_{\max,T}<\infty
\qquad\text{a.s.}
\]

\begin{theorem}[Finite horizon well-posedness]
	\label{thm:existence_uniqueness}
	
	Fix $t_0<T<\infty$. Under
	Assumptions~\ref{ass:data_path} and
	\ref{ass:rec_regular}, ReC-SDE admits
	a unique strong solution on $[t_0,T]$
	satisfying
	\[
	\E\!\left[
	\sup_{t_0\le t\le T}\norm{Z_t}^2
	\right]<\infty.
	\]
	
	Under Assumptions~\ref{ass:data_path} and
	\ref{ass:hrec_regular}, HReC-SDE admits
	a unique strong solution on $[t_0,T]$
	satisfying
	\[
	S_t>0
	\quad\text{for all }t\in[t_0,T]
	\text{ simultaneously, a.s.},
	\]
	and
	\[
	\E\!\left[
	\sup_{t_0\le t\le T}
	\left(\norm{H_t}^2+S_t^2\right)
	\right]<\infty.
	\]
	Consequently, the square root term in
	the continuous time HReC-SDE hidden diffusion
	is well defined on the positive variance
	state space.
\end{theorem}

\begin{property}[Dissipativity of the ReC-SDE drift]
	\label{prop:dissipativity_drift}
	
	Under Assumptions~\ref{ass:data_path},
	\ref{ass:rec_regular}, and
	\ref{ass:controlled_dissipativity},
	the ReC-SDE drift satisfies
	\[
	\langle r_{\mathrm R}(t,z),z\rangle
	\leq
	-(\alpha_{\mathrm R,\min}
	-C_{g,\mathrm R})\norm{z}^{2}
	+C_{0,\mathrm R}.
	\]
	Hence, the drift is dissipative whenever
	$\alpha_{\mathrm R,\min}>C_{g,\mathrm R}$.
	This bound permits an additive constant
	and is distinct from the stronger
	homogeneous dissipativity condition
	required in
	Proposition~\ref{prop:ReC-SDE_exponential_stability}.
\end{property}

\begin{proposition}[Almost sure exponential stability of ReC-SDE under strengthened conditions]
	\label{prop:ReC-SDE_exponential_stability}
	
	Suppose the ReC-SDE coefficients are
	defined for all $t\geq t_0$, and
	Assumptions~\ref{ass:data_path}
	and~\ref{ass:rec_regular} hold on every
	finite interval. Assume additionally that
	\[
	r_{\mathrm R}(t,0)=0
	\]
	and that there exists $m>0$ such that
	\begin{equation}
		\langle r_{\mathrm R}(t,z),z\rangle
		\leq
		-m\norm{z}^{2},
		\qquad
		t\geq t_0,\quad z\in\R^{d_z}.
		\label{eq:rec_dissipativity}
	\end{equation}
	
	Define
	\[
	\bar\sigma^{2}(t)
	=
	\max_{1\leq j\leq d_z}
	\sigma_{\xi,j}^{2}(t),
	\qquad
	\underline\sigma^{2}(t)
	=
	\min_{1\leq j\leq d_z}
	\sigma_{\xi,j}^{2}(t).
	\]
	Assume that
	$\sup_{t\geq t_0}\bar\sigma^{2}(t)<\infty$.
	If
	\begin{equation}
		m>
		\frac12
		\sup_{t\geq t_0}\bar\sigma^{2}(t)
		-
		\frac1{d_z}
		\inf_{t\geq t_0}\underline\sigma^{2}(t),
		\label{eq:rec_as_stability_condition}
	\end{equation}
	then the zero solution is almost surely
	exponentially stable. More precisely, for a nonzero initial state,
	the corresponding solution satisfies
\begin{equation}
	\limsup_{t\to\infty}\frac{1}{t-t_0}\log\norm{Z_t}
	\leq \frac12\sup_{u\geq t_0}\bar\sigma^{2}(u)
	-m-\frac1{d_z}\inf_{u\geq t_0}\underline\sigma^{2}(u)
	<0 \qquad\text{a.s.}
	\label{eq:rec_stability_rate}
\end{equation}
\end{proposition}

\begin{proposition}[Initial state robustness of ReC-SDE]
	\label{prop:initial_latent_perturbation}
	
	Under Assumptions~\ref{ass:data_path}
	and~\ref{ass:rec_regular}, let $Z$ and
	$\widetilde Z$ solve
	Eq.~\eqref{eq:ReC-SDE}
	with the same control path and Brownian
	motion. Suppose their initial states satisfy
	\[
	\widetilde Z(t_0)
	=
	Z(t_0)+\epsilon_0.
	\]
	Then, for every $t\in[t_0,T]$,
	\begin{equation}
		\begin{aligned}
			\E\norm{\widetilde Z(t)-Z(t)}^{2}
			\leq{}&
			\E\norm{\epsilon_0}^{2}
			\exp[-\lambda_T(t-t_0)],\\
			\lambda_T
			={}&
			2\alpha_{\mathrm R,\min}
			-2L_g^{\mathrm R}M
			-K_\sigma^{2}(T).
		\end{aligned}
		\label{eq:rec_initial_state_robustness}
	\end{equation}
	If $\lambda_T>0$, the initial state
	perturbation decays exponentially in
	mean square under this synchronous coupling.
\end{proposition}

\begin{proposition}[Hidden state perturbation bound for HReC-SDE]
	\label{prop:garch_hidden_robustness}
	
	Under Assumptions~\ref{ass:data_path}
	and~\ref{ass:hrec_regular}, let $H$ and
	$\widetilde H$ denote two HReC-SDE
	hidden-state solutions driven by the same
	control path and hidden state Brownian
	motion $W^{(h)}$.
	
	Assume that both solutions share the same
	variance process $S$ satisfying
	Eq.~\eqref{eq:hrecsde_variance}, with
	$S_{t_0}=\gamma$. The variance process
	evolves without direct dependence on
	the hidden state. Define
	\[
	\mathcal S_T
	:=
	\sigma\{S_u:t_0\leq u\leq T\},
	\]
	the sigma algebra generated by the
	variance trajectory on $[t_0,T]$.	If the initial hidden states satisfy
	\[
	\widetilde H(t_0)
	=
	H(t_0)+\epsilon_0,
	\]
	then, conditionally on the shared
	variance path,
\begin{equation}
	\E\!\left[\norm{\widetilde H(t)-H(t)}^{2}\mid\mathcal S_T\right]
	\leq \E\!\left[\norm{\epsilon_0}^{2}\mid\mathcal S_T\right]
	\exp\!\left(\left[-2\alpha_{\mathrm H,\min}
	+2L_f^{\mathrm H}M+S_{\max,T}L_\phi^{2}\right](t-t_0)\right).
	\label{eq:garch_hidden_robustness_bound}
\end{equation}
	For a realized variance path satisfying
	\[
	2\alpha_{\mathrm H,\min}
	>
	2L_f^{\mathrm H}M
	+S_{\max,T}L_\phi^{2},
	\]
	the initial hidden state perturbation
	decays exponentially in conditional
	mean square. This result applies to
	solutions sharing the same variance
	trajectory and does not establish
	a perturbation bound for different
	variance paths.
\end{proposition}

\section{Experimental setup}
\label{sec:experiments}

This section describes the experimental setup used to evaluate ReC-SDE and HReC-SDE against the comparison models. We first present the financial datasets, volatility target construction. We then describe the evaluation metrics, implementation details, and hyperparameter settings. Finally, we outline the statistical procedures used to assess differences in forecasting performance.

\subsection{Datasets and forecasting tasks}
\label{subsec:datasets}

The main empirical study considers six separately modelled univariate financial
volatility series comprising three equity indices S\&P~500
(\texttt{\^GSPC}), DJI (\texttt{\^DJI}), and NIFTY~50
(\texttt{\^NSEI}) and three commodity futures gold
(\texttt{GC=F}), silver (\texttt{SI=F}), and natural gas
(\texttt{NG=F}). The daily market data cover the period from 4 January 2016 through
30 June 2026 and has been obtained from {\it Yahoo Finance}.

For a price series \(P_t\), the daily log return is defined as
\[
\ell_t=\log P_t-\log P_{t-1}.
\]
The forecasting target is the 21 trading day rolling sample standard deviation
of the log returns,
\begin{equation}
	v_t
	=
	\sqrt{
		\frac{1}{20}
		\sum_{j=0}^{20}
		\left(\ell_{t-j}-\bar{\ell}_t\right)^2
	},
	\label{eq:supp_volatility}
\end{equation}
where \(\bar{\ell}_t\) denotes the mean of the 21 log returns in the
corresponding window.

The standard forecasting configuration uses a lookback of \(L=50\) observed
volatility values to predict the subsequent \(T_y=10\) values. Additional
experiments examine alternative lookback lengths and forecast horizons while
preserving the same target construction. Supplementary experiments also
consider direct close price forecasting for the S\&P~500 and DJI, where the
raw daily closing price is used as the target.

\subsection{Evaluation metrics}
\label{subsec:evaluation_metrics}

We evaluate the proposed and comparison models using
mean squared error (MSE), mean absolute error (MAE), quasi likelihood
loss (QLIKE), and continuous ranked probability
score (CRPS). We also report Value at Risk (VaR).
Let $v_i$ and $\widehat v_i$ denote the observed
and predicted volatility for evaluation entry $i$,
respectively, with $i=1,\ldots,N_{\mathrm{ev}}$.
All metrics are evaluated on the original
volatility scale.

\begin{enumerate}
	\item \textbf{Mean Squared Error (MSE):}
	MSE measures the average squared difference between
	observed and predicted volatility:
	\[
	\operatorname{MSE}
	=
	\frac{1}{N_{\mathrm{ev}}}
	\sum_{i=1}^{N_{\mathrm{ev}}}
	(v_i-\widehat v_i)^2.
	\]
	
	\item \textbf{Mean Absolute Error (MAE):}
	MAE measures the average absolute forecasting error:
	\[
	\operatorname{MAE}
	=
	\frac{1}{N_{\mathrm{ev}}}
	\sum_{i=1}^{N_{\mathrm{ev}}}
	|v_i-\widehat v_i|.
	\]

	\item \textbf{Quasi Likelihood Loss (QLIKE):}
	QLIKE evaluates volatility forecasts using a
	Gaussian quasi likelihood criterion:
	\begin{equation}
		\operatorname{QLIKE}
		=
		\frac{1}{N_{\mathrm{ev}}}
		\sum_{i=1}^{N_{\mathrm{ev}}}
		\left[
		\log\bigl((\widetilde v_i^+)^2\bigr)
		+
		\frac{(v_i^+)^2}{(\widetilde v_i^+)^2}
		\right],
		\label{eq:qlike}
	\end{equation}
	where $v_i^+=\max(v_i,\delta_{\mathrm{met}})$
	and $\widetilde v_i^+$ denotes the corresponding
	positive clamped forecast, with
	$\delta_{\mathrm{met}}>0$ set to the tensor
	datatype's machine epsilon. For stochastic
	models, QLIKE uses the mean of 16 forecast
	realizations, whereas deterministic models
	use a single forecast.
	
	\item \textbf{Continuous Ranked Probability Score (CRPS):}
	CRPS evaluates the agreement between a predictive
	distribution and the observed volatility.
	We compute a post hoc Gaussian CRPS:
	\begin{equation}
		\operatorname{CRPS}
		=
		\frac{1}{N_{\mathrm{ev}}}
		\sum_{i=1}^{N_{\mathrm{ev}}}
		s_{\mathrm{res}}
		\left[
		z_i(2\Phi(z_i)-1)
		+2\phi(z_i)
		-\frac{1}{\sqrt{\pi}}
		\right],
		\label{eq:gaussian_crps}
	\end{equation}
	where
	$z_i=(v_i^+-\widehat v_i^+)/s_{\mathrm{res}}$,
	$\widehat v_i^+=\max(\widehat v_i,\delta_{\mathrm{met}})$,
	and  $s_{\mathrm{res}}>0$ is a residual scale
	estimated without test observations.
	Here, $\Phi$ and $\phi$ are the standard normal
	distribution and density functions, respectively.
	
\end{enumerate}

\subsection{Hyperparameter settings}
\label{subsec:hyperparameter_selection}

To ensure a consistent comparison, hyperparameter tuning is
performed independently for each model and financial series
using Optuna under a common optimization budget. The data
are divided chronologically into training, validation, and
test sets in a 70/10/20 ratio, with hyperparameters selected
exclusively based on validation performance. All trainable
models use the AdamW optimizer. Table~\ref{tab:model_hyperparameters}
summarizes the hyperparameter search spaces and model specific
settings. Since the models have different architectures,
some hyperparameters apply only to particular methods.To assess the stability of forecasting performance and
ensure a fair comparison, all trainable models are
evaluated using four random seeds 
under a consistent experimental protocol.
The results are reported as the mean and
population standard deviation across these seeds,
accounting for variability due to random initialization
and stochastic training.

\begin{table*}[!htbp]
	\centering
	\caption{Hyperparameter search spaces and implementation settings for
		the forecasting benchmark.}
	\label{tab:model_hyperparameters}
	\setlength{\tabcolsep}{3.0pt}
	\renewcommand{\arraystretch}{1.10}
	
	\begin{tabularx}{0.92\textwidth}{llX}
		\hline
		\textbf{Model / setting}
		& \textbf{Parameter}
		& \textbf{Search space or fixed value} \\
		\hline
		
		\multicolumn{3}{c}{\textbf{Common Optuna search for trainable models}} \\
		\hline
		
		All applicable trainable models
		&
		\makecell[tl]{
			Learning rate, $\eta$\\
			Weight decay, $\lambda_{\mathrm{wd}}$\\
			Gradient clipping, $c_{\mathrm{clip}}$\\
			Batch size, $B$\\
			Hidden width, $d_h$\\
			Latent dimension, $d_z$\\
			Depth, $D$\\
			Number of trials\\
			Selection criterion
		}
		&
		\makecell[tl]{
			$[10^{-4},\,3\times10^{-3}]$, log scale\\
			$[10^{-6},\,10^{-3}]$, log scale\\
			$\{0.5,1,5\}$\\
			$\{32,64,128\}$\\
			$\{32,64,128\}$, where applicable\\
			$\{32,64,128\}$, where applicable\\
			$\{2,3,4\}$, where applicable\\
			30\\
			Minimum validation MSE
		}
		\\
		\hline
		
		\multicolumn{3}{c}{\textbf{Model specific fixed implementation settings}} \\
		\hline
		
		Neural ODE
		&
		\makecell[tl]{
			Integration method
		}
		&
		\makecell[tl]{
			Euler
		}
		\\
		\hline
		
		Neural CDE
		&
		\makecell[tl]{
			Interpolation\\
			Integration method
		}
		&
		\makecell[tl]{
			Natural cubic spline\\
			Euler
		}
		\\
		\hline
		
		Neural SDE
		&
		\makecell[tl]{
			Integration method
		}
		&
		\makecell[tl]{
			Euler Maruyama
		}
		\\
		\hline
		
		Neural LSDE/LNSDE/GSDE
		&
		\makecell[tl]{
			SDE structure\\
			Integration method
		}
		&
		\makecell[tl]{
			Linear / linear noise / geometric\\
			Euler Maruyama
		}
		\\
		\hline
		
		ANCDE
		&
		\makecell[tl]{
			Interpolation\\
			Attention slope\\
			Integration method
		}
		&
		\makecell[tl]{
			Natural cubic spline\\
			$1$\\
			Euler
		}
		\\
		\hline
		
		LEAP
		&
		\makecell[tl]{
			Interpolation\\
			Auxiliary weights, $(c_1,c_2)$\\
			Integration method
		}
		&
		\makecell[tl]{
			Natural cubic spline\\
			$(1,1)$\\
			Euler
		}
		\\
		\hline
		
		Continuum Dropout
		&
		\makecell[tl]{
			Interpolation\\
			Renewal probability, $p$\\
			Regularization, $(\lambda_1,\lambda_2)$\\
			Integration method
		}
		&
		\makecell[tl]{
			Hermite cubic coefficients\\
			$0.5$\\
			$(10,10)$\\
			Euler
		}
		\\
		\hline
		
		Chronos-2
		&
		\makecell[tl]{
			Checkpoint\\
			Mode\\
			Batch size\\
			Optimization
		}
		&
		\makecell[tl]{
			\texttt{amazon/chronos-2}\\
			Zero shot, deterministic\\
			$16$\\
			None
		}
		\\
		\hline
		
		\textbf{ReC-SDE}
		&
		\makecell[tl]{
			Interpolation\\
			Integration method\\
			SDE function projection
		}
		&
		\makecell[tl]{
			Natural cubic spline\\
			EulerMaruyama\\
			$[-0.1,0.1]$
		}
		\\
		\hline
		
		\textbf{HReC-SDE}
		&
		\makecell[tl]{
			Interpolation\\
			Integration method\\
			SDE function projection\\
			Numerical variance floor
		}
		&
		\makecell[tl]{
			Natural cubic spline\\
			Euler Maruyama\\
			$[-0.1,0.1]$\\
			$\varepsilon_{\mathrm{num}}=10^{-6}$
		}
		\\
		\hline
		
	\end{tabularx}
\end{table*}

\subsection{Comparison models}
The main volatility benchmark contains ten comparison methods: a vendored
GRU-ODE forecasting wrapper reported as Neural ODE \citep{chen2018neuralode},
Neural CDE \citep{kidger2020neuralcde}, Neural SDE
\citep{tzen2019neuralsde,li2020scalable}, the vendored Stable Neural-SDE
runtime configurations denoted Neural LSDE, Neural LNSDE, and Neural GSDE
\citep{oh2024stable}, ANCDE \citep{jhin2024ancde}, LEAP
\citep{jhin2023leap}, Continuum Dropout \citep{lee2026continuum}, and
Chronos-2 \citep{ansari2025chronos}. Together with ReC-SDE and HReC-SDE this
gives twelve rows. Chronos-2 is evaluated zero shot; the other eleven methods
are trained under the common wrapper level protocol.
Model specific adapter details are given in
Table~\ref{tab:model_hyperparameters}.

\subsection{Statistical analysis}
\label{subsec:statistical_analysis}

To assess differences in forecasting performance
across the six volatility series, we do
nonparametric statistical tests based on
dataset level MSE. The Friedman test is first
applied to the performance ranks of the competing
models across datasets \citep{friedman1937ranks}.
When the omnibus test indicates an overall
difference, ReC-SDE is compared pairwise with
each competing model using the exact one sided
Wilcoxon signed rank test
\citep{wilcoxon1945individual}.

For each dataset $i$, let $x_i$ and $y_i$
denote the MSE values of ReC-SDE and the
comparison model, respectively, and define
\[
d_i=x_i-y_i.
\]
Since lower MSE indicates better forecasting
performance, $d_i<0$ represents a win for
ReC-SDE, whereas $d_i>0$ represents a loss.
After excluding zero differences, let $N_k$
denote the number of nonzero pairs and $R_i$
the rank of $|d_i|$, using average ranks
for tied absolute differences. The Wilcoxon
positive rank statistic is defined as
\begin{equation}
	W^+
	=
	\sum_{i=1}^{N_k}
	\mathbf{1}(d_i>0)R_i,
	\label{eq:wilcoxon_statistic}
\end{equation}
where $\mathbf{1}(\cdot)$ denotes the
indicator function. Smaller values of $W^+$
favor ReC-SDE.

Under the signed rank assumption of a
symmetric distribution of paired differences,
the one sided hypotheses are
\[
H_0:\operatorname{median}(D)\ge 0,
\qquad
H_1:\operatorname{median}(D)<0,
\]
where $D$ denotes the paired MSE difference.
The test is evaluated at the zero location
null, with smaller $p$ values providing
evidence of lower MSE for ReC-SDE.

Given the small number of datasets, exact
signed rank $p$ values are used instead of
the large sample normal approximation.
Table~\ref{tab:rec_sde_statistical_test}
reports the average Friedman ranks, pairwise
$p$ values, and numbers of wins, ties, and
losses for ReC-SDE. The nominal significance
level is set to $0.05$.

\section{Results and discussion}
\label{sec:results}

We first compare volatility forecasting accuracy across six financial series. We then report the
cross series statistical comparison and evaluate sensitivity to temporal
context, architectural components, hyperparameters, and missing observations.
The main benchmark uses $L=50$ and $T_y=10$. Unless otherwise stated,
results are summarized across four random seeds using the mean and population
standard deviation.


\subsection{Volatility forecasting performance}
\label{subsec:volatility_results}

Tables~\ref{tab:volatility_mse_mae} and
\ref{tab:volatility_qlike_crps} compare the forecasting
performance of ReC-SDE and HReC-SDE with the benchmark
models across six financial volatility series.
The proposed models achieve the two lowest MSE values
on all six datasets. Compared with the strongest
competing baseline on each series, the best proposed
model reduces MSE by 10.31\% on S\&P~500, 35.31\%
on DJI, 5.35\% on NIFTY~50, 16.37\% on gold,
8.53\% on silver, and 22.25\% on natural gas.
ReC-SDE achieves the lowest MSE on DJI, gold, and
silver, whereas HReC-SDE performs best on S\&P~500,
NIFTY~50, and natural gas. The MAE results largely
follow this pattern, Although ANCDE achieves the lowest MAE on silver,
the proposed models maintain favorable point forecasting
performance across all six series. Neural CDE and
ANCDE incorporate observation path information through
controlled dynamics, while Stable Neural SDEs
\citep{oh2024stable} introduce observations into the
drift through a learned transformation of the latent
state and control path. In contrast, ReC-SDE and
HReC-SDE explicitly couple the derivative of the
interpolated observation path with a coordinate wise
mean-reverting latent drift, while retaining stochastic
diffusion. The consistent MSE improvements over
these baselines demonstrate the effectiveness of
this controlled mean-reverting formulation for
the evaluated financial volatility series.
The consistent reductions in forecasting error
demonstrate the effectiveness of the proposed
formulations across the evaluated financial series.

The QLIKE results show that HReC-SDE achieves the
lowest loss on four of the six series, including
S\&P~500, DJI, gold, and silver. These results
demonstrate the effectiveness of its stochastic
variance augmented formulation for variance scale
forecasting on these series. However, Neural LNSDE
and Neural LSDE perform best on NIFTY~50 and
natural gas, respectively. These differences
indicate that improvements in point forecasting
accuracy do not necessarily translate into lower
variance scale forecasting loss. For Gaussian
CRPS, the best proposed model reduces the score
by 6.50\% on S\&P~500, 10.18\% on DJI,
1.83\% on NIFTY~50, 9.20\% on gold, and
10.32\% on natural gas, relative to the strongest
competing baseline. ANCDE achieves the lowest
CRPS on silver. These findings establish the
strong empirical performance of ReC-SDE and
HReC-SDE across multiple evaluation criteria,
while also showing that their relative advantages
depend on the financial series and forecasting metric.

\begin{table}[!htbp]
	\centering
	\caption{Volatility forecasting performance in terms of MSE and MAE.
		Values are mean ($\pm$) population standard deviation.
		Lower values are better.}
	\label{tab:volatility_mse_mae}
	\setlength{\tabcolsep}{2.8pt}
	\renewcommand{\arraystretch}{1.08}
	
	\resizebox{\linewidth}{!}{%
		\begin{tabular}{@{}lcccccc@{}}
			\toprule
			\textbf{Model}
			& \textbf{S\&P 500}
			& \textbf{DJI}
			& \textbf{NIFTY 50}
			& \textbf{Gold}
			& \textbf{Silver}
			& \textbf{Natural Gas} \\
			\midrule
			
			\multicolumn{7}{c}{\textbf{MSE $\boldsymbol{\times 10^{-5}}$}} \\
			\midrule
			
			Neural ODE
			& $8.364 \pm 4.408$
			& $3.065 \pm 1.638$
			& $1.551 \pm 0.364$
			& $10.132 \pm 7.338$
			& $85.612 \pm 41.267$
			& $94.595 \pm 14.268$ \\
			
			Neural CDE
			& $1.842 \pm 0.324$
			& $2.406 \pm 1.061$
			& $1.431 \pm 0.329$
			& $3.097 \pm 0.272$
			& $22.401 \pm 5.613$
			& $65.395 \pm 8.015$ \\
			
			Neural SDE
			& $2.725 \pm 0.087$
			& $1.726 \pm 0.113$
			& $1.275 \pm 0.013$
			& $6.203 \pm 0.072$
			& $39.569 \pm 0.402$
			& $99.021 \pm 3.912$ \\
			
			Neural LSDE
			& $1.763 \pm 0.121$
			& $1.546 \pm 0.411$
			& $1.086 \pm 0.253$
			& $4.937 \pm 0.475$
			& $48.239 \pm 19.897$
			& $75.986 \pm 9.197$ \\
			
			Neural LNSDE
			& $1.849 \pm 0.251$
			& $1.554 \pm 0.401$
			& $1.085 \pm 0.346$
			& $4.746 \pm 0.267$
			& $38.330 \pm 15.438$
			& $80.863 \pm 7.723$ \\
			
			Neural GSDE
			& $2.459 \pm 0.484$
			& $1.748 \pm 0.494$
			& $1.778 \pm 0.909$
			& $4.529 \pm 0.352$
			& $28.767 \pm 11.567$
			& $89.475 \pm 8.195$ \\
			
			ANCDE
			& $1.591 \pm 0.147$
			& $1.470 \pm 0.510$
			& $1.286 \pm 0.223$
			& $3.409 \pm 0.390$
			& $19.370 \pm 4.217$
			& $71.799 \pm 20.409$ \\
			
			Continuum Dropout
			& $2.221 \pm 0.094$
			& $1.513 \pm 0.195$
			& $1.124 \pm 0.166$
			& $4.584 \pm 0.161$
			& $32.077 \pm 5.774$
			& $82.470 \pm 5.145$ \\
			
			LEAP
			& $2.805 \pm 0.259$
			& $1.767 \pm 0.178$
			& $1.353 \pm 0.071$
			& $6.472 \pm 0.256$
			& $57.689 \pm 12.690$
			& $144.505 \pm 36.230$ \\
			
			Chronos-2
			& $4.124 \pm 0.000$
			& $2.877 \pm 0.000$
			& $2.242 \pm 0.000$
			& $8.680 \pm 0.000$
			& $37.119 \pm 0.000$
			& $124.014 \pm 0.000$ \\
			
			\midrule
			
			\textbf{ReC-SDE}
			& $\underline{1.435 \pm 0.027}$
			& $\mathbf{0.951 \pm 0.059}$
			& $\underline{1.028 \pm 0.052}$
			& $\mathbf{2.590 \pm 0.102}$
			& $\mathbf{17.718 \pm 1.959}$
			& $\underline{51.828 \pm 2.086}$ \\
			
			\textbf{HReC-SDE}
			& $\mathbf{1.427 \pm 0.059}$
			& $\underline{1.041 \pm 0.154}$
			& $\mathbf{1.027 \pm 0.057}$
			& $\underline{2.661 \pm 0.187}$
			& $\underline{18.010 \pm 2.974}$
			& $\mathbf{50.846 \pm 0.769}$ \\
			
			\midrule
			\multicolumn{7}{c}{\textbf{MAE $\boldsymbol{\times 10^{-3}}$}} \\
			\midrule
			
			Neural ODE
			& $4.487 \pm 0.951$
			& $2.863 \pm 0.409$
			& $2.601 \pm 0.254$
			& $6.140 \pm 1.929$
			& $15.195 \pm 3.754$
			& $17.894 \pm 1.124$ \\
			
			Neural CDE
			& $2.711 \pm 0.281$
			& $2.449 \pm 0.238$
			& $2.165 \pm 0.245$
			& $3.518 \pm 0.170$
			& $7.205 \pm 0.610$
			& $12.482 \pm 0.665$ \\
			
			Neural SDE
			& $3.220 \pm 0.164$
			& $2.521 \pm 0.152$
			& $2.809 \pm 0.043$
			& $5.211 \pm 0.081$
			& $10.374 \pm 0.067$
			& $15.689 \pm 0.440$ \\
			
			Neural LSDE
			& $2.749 \pm 0.145$
			& $2.565 \pm 0.452$
			& $1.997 \pm 0.142$
			& $4.630 \pm 0.171$
			& $11.759 \pm 1.197$
			& $15.349 \pm 1.163$ \\
			
			Neural LNSDE
			& $2.733 \pm 0.049$
			& $2.318 \pm 0.209$
			& $2.000 \pm 0.203$
			& $4.382 \pm 0.134$
			& $10.806 \pm 2.324$
			& $15.083 \pm 0.594$ \\
			
			Neural GSDE
			& $3.117 \pm 0.292$
			& $2.464 \pm 0.199$
			& $2.372 \pm 0.336$
			& $4.287 \pm 0.155$
			& $10.111 \pm 1.559$
			& $16.168 \pm 1.571$ \\
			
			ANCDE
			& $2.603 \pm 0.176$
			& $2.210 \pm 0.206$
			& $2.090 \pm 0.233$
			& $3.727 \pm 0.249$
			& $\mathbf{6.897 \pm 0.258}$
			& $12.894 \pm 1.876$ \\
			
			Continuum Dropout
			& $3.021 \pm 0.093$
			& $2.324 \pm 0.088$
			& $2.132 \pm 0.087$
			& $4.295 \pm 0.087$
			& $9.376 \pm 0.866$
			& $15.157 \pm 0.249$ \\
			
			LEAP
			& $3.349 \pm 0.175$
			& $2.682 \pm 0.184$
			& $2.905 \pm 0.057$
			& $5.181 \pm 0.144$
			& $11.969 \pm 0.929$
			& $18.051 \pm 0.893$ \\
			
			Chronos-2
			& $5.072 \pm 0.000$
			& $4.077 \pm 0.000$
			& $3.785 \pm 0.000$
			& $6.951 \pm 0.000$
			& $12.970 \pm 0.000$
			& $24.486 \pm 0.000$ \\
			
			\midrule
			
			\textbf{ReC-SDE}
			& $\underline{2.445 \pm 0.033}$
			& $\mathbf{1.982 \pm 0.025}$
			& $\underline{1.937 \pm 0.031}$
			& $\mathbf{3.205 \pm 0.059}$
			& $\underline{7.056 \pm 0.526}$
			& $\underline{11.504 \pm 0.413}$ \\
			
			\textbf{HReC-SDE}
			& $\mathbf{2.425 \pm 0.066}$
			& $\underline{1.995 \pm 0.034}$
			& $\mathbf{1.926 \pm 0.070}$
			& $\underline{3.236 \pm 0.091}$
			& $7.238 \pm 0.560$
			& $\mathbf{11.239 \pm 0.063}$ \\
			
			\bottomrule
		\end{tabular}%
	}
\end{table}

\begin{table}[!htbp]
	\centering
	\caption{Volatility forecasting performance in terms of QLIKE
		and Gaussian CRPS. Values are mean ($\pm$) population standard
		deviation. Lower values are better.}
	\label{tab:volatility_qlike_crps}
	\setlength{\tabcolsep}{2.8pt}
	\renewcommand{\arraystretch}{1.08}
	
	\resizebox{\linewidth}{!}{%
		\begin{tabular}{@{}lcccccc@{}}
			\toprule
			\textbf{Model}
			& \textbf{S\&P 500}
			& \textbf{DJI}
			& \textbf{NIFTY 50}
			& \textbf{Gold}
			& \textbf{Silver}
			& \textbf{Natural Gas} \\
			\midrule
			
			\multicolumn{7}{c}{\textbf{QLIKE}} \\
			\midrule
			
			Neural ODE
			& $0.152 \pm 8.669$
			& $-8.013 \pm 0.511$
			& $-6.417 \pm 1.604$
			& $159.578 \pm 127.530$
			& $808.930 \pm 531.291$
			& $60.212 \pm 27.710$ \\
			
			Neural CDE
			& $-8.392 \pm 0.034$
			& $-8.446 \pm 0.061$
			& $-0.091 \pm 9.535$
			& $-6.744 \pm 1.399$
			& $14.544 \pm 24.036$
			& $21.584 \pm 37.602$ \\
			
			Neural SDE
			& $-8.086 \pm 0.037$
			& $-8.269 \pm 0.052$
			& $-8.434 \pm 0.018$
			& $-6.566 \pm 0.122$
			& $-5.075 \pm 0.045$
			& $-4.397 \pm 0.050$ \\
			
			Neural LSDE
			& $-8.361 \pm 0.054$
			& $-8.482 \pm 0.013$
			& $\underline{-8.555 \pm 0.027}$
			& $-6.848 \pm 0.293$
			& $353.840 \pm 13.803$
			& $\mathbf{-4.855 \pm 0.133}$ \\
			
			Neural LNSDE
			& $-8.316 \pm 0.049$
			& $-8.415 \pm 0.059$
			& $\mathbf{-8.565 \pm 0.036}$
			& $-6.960 \pm 0.133$
			& $296.789 \pm 407.460$
			& $-4.800 \pm 0.105$ \\
			
			Neural GSDE
			& $-8.250 \pm 0.098$
			& $-8.040 \pm 0.628$
			& $-8.531 \pm 0.041$
			& $-6.960 \pm 0.485$
			& $81.898 \pm 174.402$
			& $-4.701 \pm 0.100$ \\
			
			ANCDE
			& $\underline{-8.402 \pm 0.006}$
			& $-8.493 \pm 0.018$
			& $-2.144 \pm 7.638$
			& $\underline{-7.374 \pm 0.064}$
			& $-1.247 \pm 10.081$
			& $69.166 \pm 139.144$ \\
			
			Continuum Dropout
			& $-8.332 \pm 0.020$
			& $-8.396 \pm 0.042$
			& $-8.539 \pm 0.014$
			& $-7.086 \pm 0.031$
			& $\underline{-5.702 \pm 0.270}$
			& $\underline{-4.804 \pm 0.085}$ \\
			
			LEAP
			& $-7.854 \pm 0.462$
			& $-8.154 \pm 0.193$
			& $-8.258 \pm 0.359$
			& $-1.747 \pm 5.517$
			& $39.193 \pm 38.598$
			& $15.871 \pm 17.355$ \\
			
			Chronos-2
			& $46.726 \pm 0.000$
			& $14.929 \pm 0.000$
			& $9.341 \pm 0.000$
			& $88.625 \pm 0.000$
			& $275.446 \pm 0.000$
			& $666.022 \pm 0.000$ \\
			
			\midrule
			
			\textbf{ReC-SDE}
			& $-8.387 \pm 0.035$
			& $\underline{-8.498 \pm 0.030}$
			& $-8.192 \pm 0.257$
			& $-6.148 \pm 1.599$
			& $-3.551 \pm 5.401$
			& $2.873 \pm 5.260$ \\
			
			\textbf{HReC-SDE}
			& $\mathbf{-8.416 \pm 0.017}$
			& $\mathbf{-8.512 \pm 0.008}$
			& $-8.163 \pm 0.419$
			& $\mathbf{-7.463 \pm 0.118}$
			& $\mathbf{-6.248 \pm 0.021}$
			& $9.418 \pm 4.428$ \\
			
			\midrule
			\multicolumn{7}{c}{\textbf{Gaussian CRPS $\boldsymbol{\times 10^{-3}}$}} \\
			\midrule
			
			Neural ODE
			& $3.735 \pm 0.942$
			& $2.335 \pm 0.342$
			& $1.971 \pm 0.227$
			& $4.483 \pm 0.852$
			& $10.831 \pm 2.395$
			& $13.788 \pm 0.756$ \\
			
			Neural CDE
			& $2.080 \pm 0.196$
			& $1.978 \pm 0.221$
			& $1.715 \pm 0.119$
			& $2.890 \pm 0.156$
			& $6.161 \pm 0.559$
			& $10.275 \pm 0.597$ \\
			
			Neural SDE
			& $2.721 \pm 0.066$
			& $2.369 \pm 0.053$
			& $2.089 \pm 0.013$
			& $4.295 \pm 0.063$
			& $8.814 \pm 0.062$
			& $12.660 \pm 0.460$ \\
			
			Neural LSDE
			& $2.155 \pm 0.189$
			& $1.936 \pm 0.297$
			& $1.604 \pm 0.106$
			& $4.152 \pm 0.156$
			& $9.220 \pm 0.170$
			& $12.403 \pm 1.404$ \\
			
			Neural LNSDE
			& $2.163 \pm 0.106$
			& $1.854 \pm 0.177$
			& $1.588 \pm 0.193$
			& $3.956 \pm 0.183$
			& $9.426 \pm 1.818$
			& $12.111 \pm 0.537$ \\
			
			Neural GSDE
			& $2.501 \pm 0.262$
			& $1.931 \pm 0.158$
			& $1.912 \pm 0.336$
			& $3.700 \pm 0.257$
			& $8.904 \pm 1.195$
			& $13.252 \pm 1.867$ \\
			
			ANCDE
			& $1.984 \pm 0.096$
			& $1.778 \pm 0.157$
			& $1.688 \pm 0.150$
			& $3.090 \pm 0.245$
			& $\mathbf{5.865 \pm 0.235}$
			& $10.574 \pm 1.525$ \\
			
			Continuum Dropout
			& $2.339 \pm 0.075$
			& $1.808 \pm 0.085$
			& $1.657 \pm 0.071$
			& $3.694 \pm 0.149$
			& $7.917 \pm 0.694$
			& $12.097 \pm 0.219$ \\
			
			LEAP
			& $2.776 \pm 0.115$
			& $2.424 \pm 0.104$
			& $2.158 \pm 0.046$
			& $4.285 \pm 0.126$
			& $10.000 \pm 0.653$
			& $14.686 \pm 0.758$ \\
			
			Chronos-2
			& $3.356 \pm 0.001$
			& $2.741 \pm 0.000$
			& $2.566 \pm 0.001$
			& $5.479 \pm 0.000$
			& $10.322 \pm 0.000$
			& $17.479 \pm 0.001$ \\
			
			\midrule
			
			\textbf{ReC-SDE}
			& $\underline{1.886 \pm 0.025}$
			& $\mathbf{1.597 \pm 0.026}$
			& $\underline{1.566 \pm 0.028}$
			& $\mathbf{2.624 \pm 0.059}$
			& $\underline{6.026 \pm 0.501}$
			& $\underline{9.465 \pm 0.378}$ \\
			
			\textbf{HReC-SDE}
			& $\mathbf{1.855 \pm 0.035}$
			& $\underline{1.615 \pm 0.033}$
			& $\mathbf{1.559 \pm 0.042}$
			& $\underline{2.640 \pm 0.084}$
			& $6.173 \pm 0.522$
			& $\mathbf{9.215 \pm 0.066}$ \\
			
			\bottomrule
		\end{tabular}%
	}
\end{table}

\begin{table}[!htbp]
	\centering
	\caption{Cross series non parametric comparison of MSE over the six volatility
		series. Average rank is computed across datasets, with lower values indicating
		better performance. W/T/L gives the number of wins, ties, and losses of
		ReC-SDE relative to each comparison method. Reported \(p\) values are raw
		exact one sided Wilcoxon signed rank values without multiplicity adjustment.}
	\label{tab:rec_sde_statistical_test}
	\begin{tabular}{lccc}
		\hline
		\textbf{Model}
		& \textbf{Average rank} \(\downarrow\)
		& \textbf{W/T/L}
		& \textbf{ \(p\) value} \\
		\hline
		ReC-SDE             & \textbf{1.500} & --    & --      \\
		HReC-SDE            & \textbf{1.500} & 3/0/3 & 0.4219  \\
		ANCDE               & 4.000          & 6/0/0 & 0.0156  \\
		Neural CDE          & 5.667          & 6/0/0 & 0.0156  \\
		Continuum Dropout   & 5.833          & 6/0/0 & 0.0156  \\
		Neural LSDE         & 6.000          & 6/0/0 & 0.0156  \\
		Neural LNSDE        & 6.000          & 6/0/0 & 0.0156  \\
		Neural GSDE         & 7.500          & 6/0/0 & 0.0156  \\
		Neural SDE          & 8.333          & 6/0/0 & 0.0156  \\
		LEAP                & 10.000         & 6/0/0 & 0.0156  \\
		Chronos-2           & 10.500         & 6/0/0 & 0.0156  \\
		Neural ODE          & 11.167         & 6/0/0 & 0.0156  \\
		\hline
	\end{tabular}
\end{table}

\subsection{Lookback and forecast horizon sensitivity}
\label{subsec:sensitivity}

\begin{figure}[!htbp]
	\centering
	\includegraphics[width=0.98\linewidth]{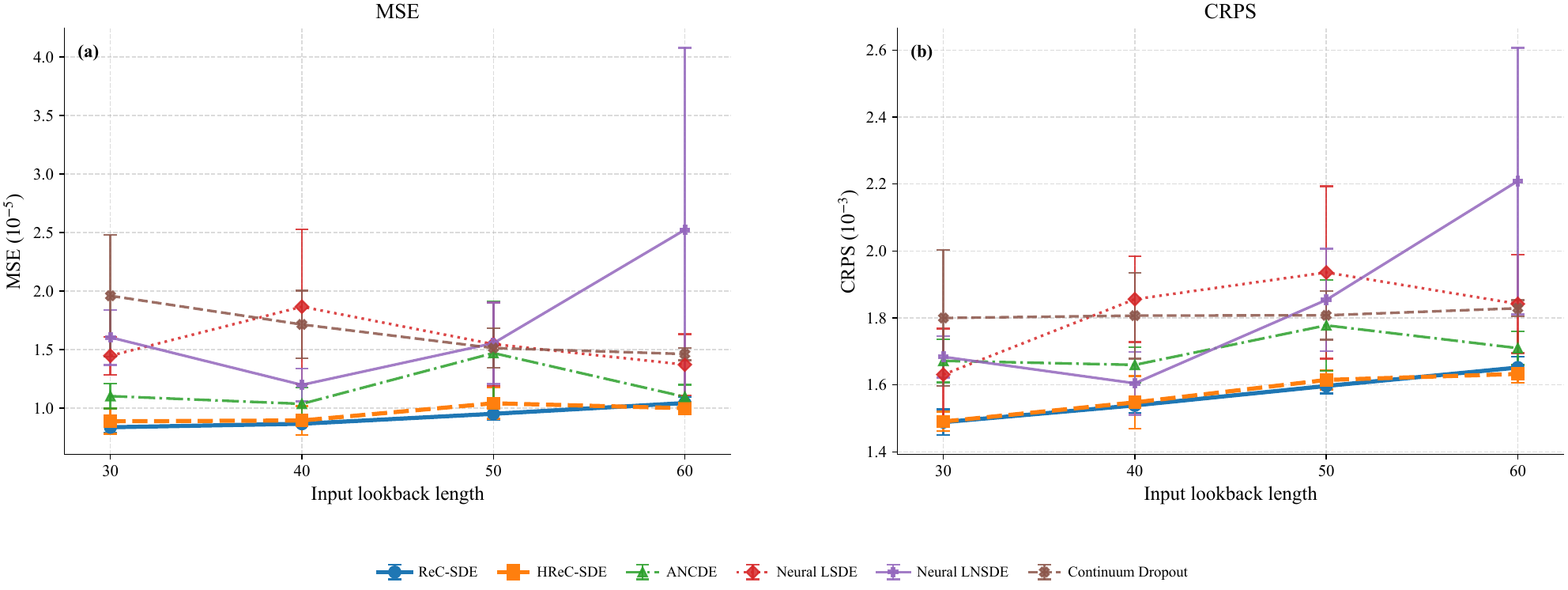}
	\caption{Sensitivity to input lookback length. Panels show MSE and
		Gaussian CRPS for lookback lengths of 30, 40, 50, and 60.
		Points and error bars represent the mean and standard
		deviation across seeds, respectively. Lower values are better.}
	\label{fig:lookback_sensitivity}
\end{figure}

We evaluate the sensitivity of the proposed models to
different lookback lengths and forecast horizons on DJI.
For each seed, the hyperparameters selected for the
standard $L=50$, $T_y=10$ benchmark are retained, and
the models are retrained without additional
hyperparameter optimization. Figure~\ref{fig:lookback_sensitivity}
presents the results for $L\in\{30,40,50,60\}$.
Proposed models are achieves the lowest mean MSE across all evaluated lookbacks. For Gaussian CRPS, ReC-SDE
performs best at $L=30$, $40$, and $50$, whereas
HReC-SDE achieves the lowest score at $L=60$.
Both models exhibit relatively small variations
in forecasting error as the lookback length
increases, while several competing methods,
particularly Neural LNSDE, show larger performance
fluctuations. These results demonstrate the
consistent performance of the proposed models
across the evaluated observation window lengths.

\begin{figure}[!htbp]
	\centering
	\includegraphics[width=0.98\linewidth]{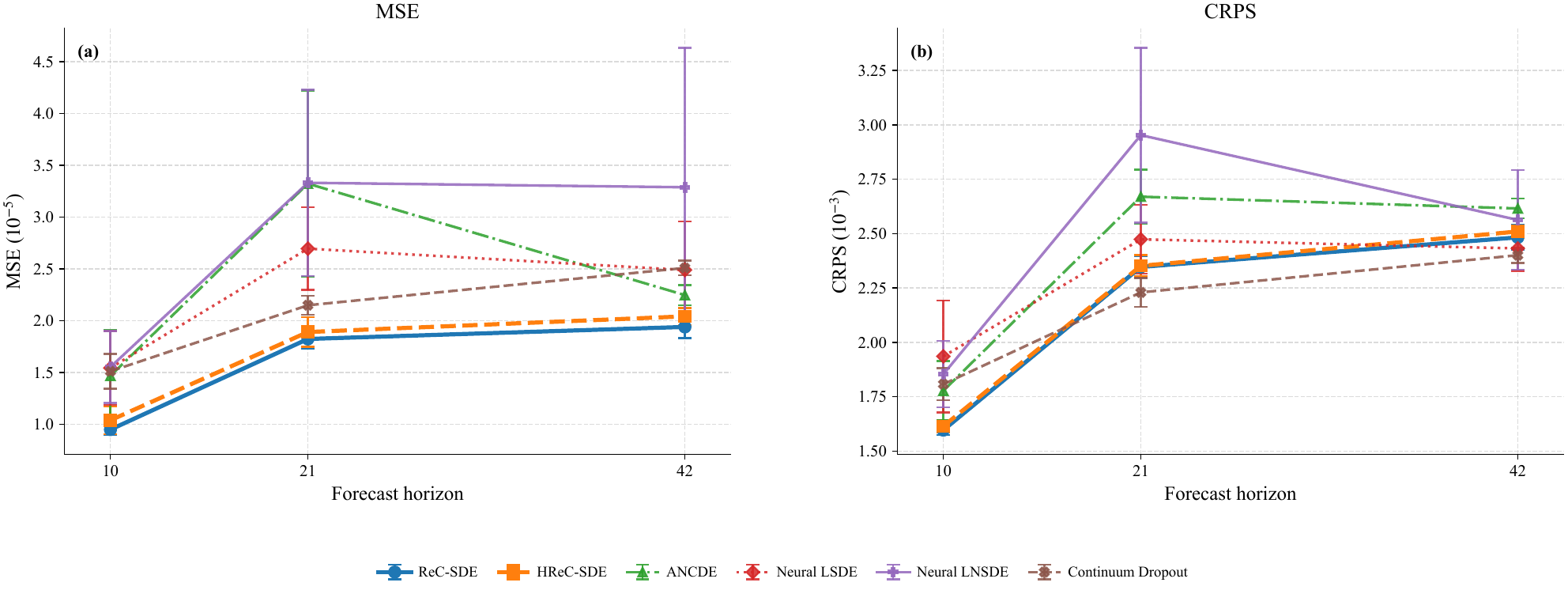}
	\caption{Multi horizon forecasting performance. Panels show MSE and
		Gaussian CRPS for forecast horizons of 10, 21, and 42.
		Points and error bars represent the mean and standard
		deviation across seeds, respectively. Lower values are better.}
	\label{fig:multi_horizon}
\end{figure}

Figure~\ref{fig:multi_horizon} compares forecasting
performance for $T_y\in\{10,21,42\}$. The forecasting
errors of both proposed models increase with the
prediction horizon, reflecting the greater difficulty
of longer term volatility forecasting. Nevertheless,
ReC-SDE maintains the lowest mean MSE at all three
horizons, followed closely by HReC-SDE. For Gaussian
CRPS, ReC-SDE achieves the lowest score at the
shortest horizon, whereas Continuum Dropout performs
best at $T_y=21$ and $T_y=42$. These results show
that the proposed models retain their advantage
in point forecasting accuracy as the horizon
increases, although their superiority does not
extend consistently to Gaussian CRPS at longer
forecast horizons.

\begin{figure}[!htbp]
	\centering
	\includegraphics[width=0.88\linewidth]{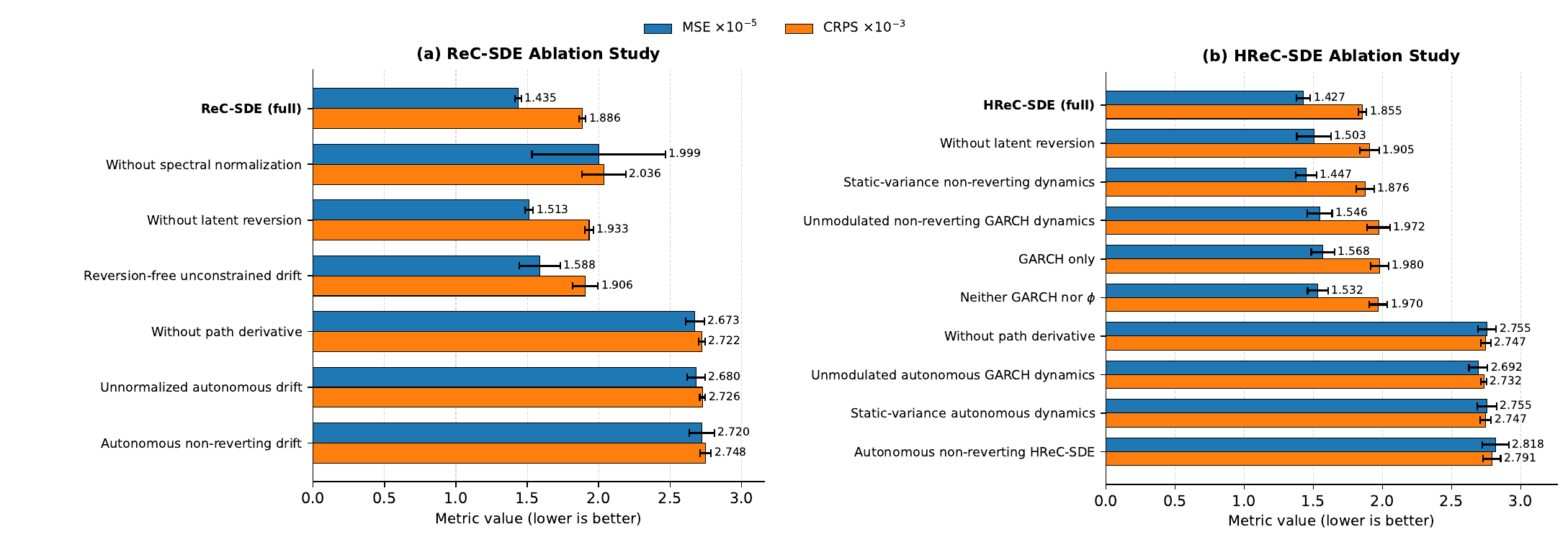}
	\caption{Component ablations for (a) ReC-SDE and (b) HReC-SDE.
		Horizontal bars report MSE \((\times 10^{-5})\) and CRPS
		\((\times 10^{-3})\), with error bars showing variability across runs.
		Lower values indicate better performance.}
	\label{fig:rec_hrec_ablation}
\end{figure}

\subsection{Hyperparameter sensitivity}
\label{subsec:supp_sensitivity}

We conduct a one-factor-at-a-time sensitivity analysis on S\&P~500.
Hidden width and latent dimension are varied over $\{16,32,64,128\}$,
model specific depth over $\{1,2,3,4\}$, and the learning rate
multiplier over $\{0.25,0.5,1,2\}$. Each setting is retrained while
all other seed specific selected hyperparameters remain fixed.

\begin{figure}[!htbp]
	\centering
	\includegraphics[width=0.98\linewidth]{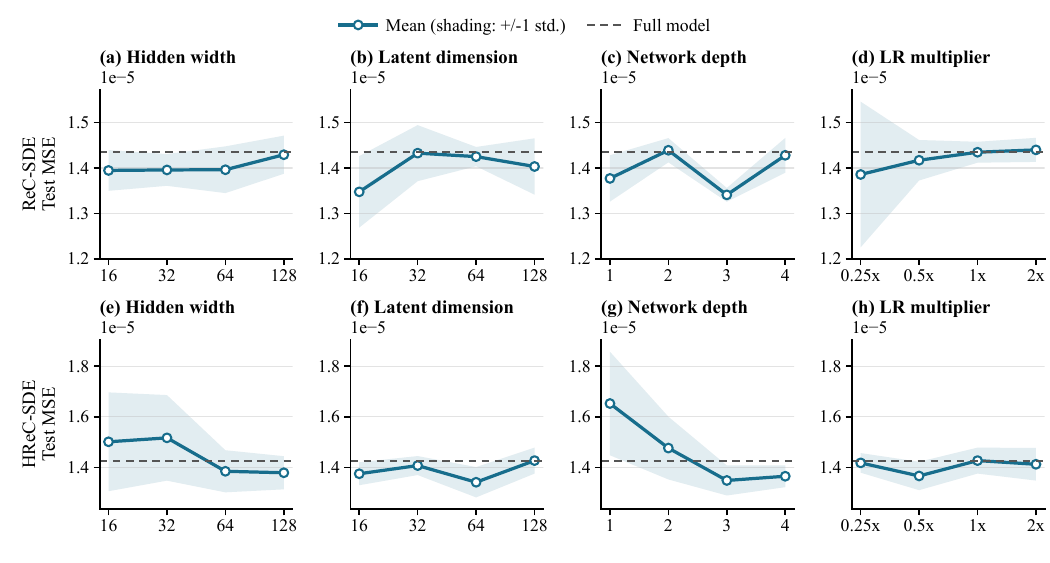}
	\caption{One factor hyperparameter sensitivity of ReC-SDE and HReC-SDE
		on S\&P~500 volatility forecasting. Columns vary hidden width, latent
		dimension, network depth, and the learning rate multiplier. Points show
		mean test MSE, and shaded regions denote one population standard
		deviation.}
	\label{fig:sensitivity}
\end{figure}

Figure~\ref{fig:sensitivity} shows comparatively moderate variation
for ReC-SDE across hidden widths, latent dimensions, and learning rate
multipliers; network depth has a larger effect. HReC-SDE shows greater
sensitivity, particularly to network depth and learning rate scaling,
whereas changes in width and latent dimension have smaller effects in the
supplied results. These one factor experiments describe sensitivity around
the selected configurations.

\subsection{Missing observation robustness}
\label{subsec:missing_results}

We evaluate the robustness of the proposed models under
$30\%$ and $40\%$ missing observations on DJI and natural gas.
For this experiment, we select eight of the best performing
models from the main benchmark comparisons in
Tables~\ref{tab:volatility_mse_mae} and
\ref{tab:volatility_qlike_crps}. The hyperparameter
configurations selected on the complete data benchmark
are retained without additional tuning.

Table~\ref{tab:dji_ng_missing_results} presents the
forecasting results under the two missingness levels.
ReC-SDE achieves the lowest MSE and MAE across both
datasets and all evaluated settings. Compared with the
strongest competing baseline, ReC-SDE reduces MSE by
2.99\% and 0.59\% on DJI at $30\%$ and $40\%$
missingness, respectively, with corresponding MAE
reductions of 1.09\% and 0.76\%. On natural gas,
the improvements are more pronounced, with MSE
reductions of 3.85\% and 9.16\%, and MAE reductions
of 6.06\% and 3.85\% at the respective missingness
levels. HReC-SDE achieves the second lowest errors
on both datasets at $30\%$ missingness, whereas
ANCDE and Neural LSDE rank second on DJI and
natural gas, respectively, at $40\%$ missingness.
While several comparison methods remain competitive
under incomplete observations, ReC-SDE consistently
maintains the lowest forecasting errors. These
findings support the effectiveness of combining
observation path control, coordinate wise mean
reversion, and stochastic latent dynamics when
portions of the input history are unavailable.
The results further demonstrate that ReC-SDE
maintains its forecasting advantage under the
evaluated missingness levels without requiring
missingness specific hyperparameter tuning.

\begin{table}[!htbp]
	\centering
	\caption{Forecasting performance under 30\% and 40\% missing observations
		on DJI and natural gas, reported as mean $\pm$ standard deviation
		across seeds. MSE and MAE are scaled by $10^{-5}$ and $10^{-3}$,
		respectively. Lower values indicate better performance.}
	\label{tab:dji_ng_missing_results}
	\setlength{\tabcolsep}{2.4pt}
	\renewcommand{\arraystretch}{1.10}
	
	\resizebox{\linewidth}{!}{%
		\begin{tabular}{lcc|cc|cc|cc}
			\toprule
			\multirow{3}{*}{\textbf{Model}}
			& \multicolumn{4}{c|}{\textbf{DJI}}
			& \multicolumn{4}{c}{\textbf{Natural Gas (NG=F)}} \\
			\cmidrule(lr){2-5}
			\cmidrule(lr){6-9}
			& \multicolumn{2}{c|}{\textbf{30\% Missing}}
			& \multicolumn{2}{c|}{\textbf{40\% Missing}}
			& \multicolumn{2}{c|}{\textbf{30\% Missing}}
			& \multicolumn{2}{c}{\textbf{40\% Missing}} \\
			\cmidrule(lr){2-3}
			\cmidrule(lr){4-5}
			\cmidrule(lr){6-7}
			\cmidrule(lr){8-9}
			& \textbf{MSE} $\downarrow$
			& \textbf{MAE} $\downarrow$
			& \textbf{MSE} $\downarrow$
			& \textbf{MAE} $\downarrow$
			& \textbf{MSE} $\downarrow$
			& \textbf{MAE} $\downarrow$
			& \textbf{MSE} $\downarrow$
			& \textbf{MAE} $\downarrow$ \\
			\midrule
			
			Neural LSDE
			& $1.405{\pm}0.374$
			& $2.294{\pm}0.100$
			& $1.565{\pm}0.518$
			& $2.364{\pm}0.184$
			& $78.072{\pm}6.985$
			& $14.367{\pm}0.389$
			& $\underline{83.122{\pm}4.161}$
			& $\underline{14.330{\pm}0.438}$ \\
			
			Neural SDE
			& $1.685{\pm}0.029$
			& $2.447{\pm}0.116$
			& $1.657{\pm}0.044$
			& $2.467{\pm}0.102$
			& $103.766{\pm}2.636$
			& $16.038{\pm}0.313$
			& $104.497{\pm}2.340$
			& $16.157{\pm}0.240$ \\
			
			Neural LNSDE
			& $1.643{\pm}0.509$
			& $2.440{\pm}0.226$
			& $1.415{\pm}0.466$
			& $2.345{\pm}0.420$
			& $82.150{\pm}6.698$
			& $14.742{\pm}0.558$
			& $89.245{\pm}6.325$
			& $15.531{\pm}1.197$ \\
			
			LEAP
			& $1.968{\pm}0.440$
			& $2.663{\pm}0.200$
			& $2.260{\pm}0.591$
			& $2.850{\pm}0.195$
			& $188.749{\pm}57.052$
			& $19.447{\pm}1.855$
			& $221.181{\pm}103.895$
			& $19.798{\pm}1.961$ \\
			
			ANCDE
			& $1.416{\pm}0.192$
			& $2.314{\pm}0.136$
			& $\underline{1.349{\pm}0.086}$
			& $\underline{2.241{\pm}0.125}$
			& $90.993{\pm}26.986$
			& $15.442{\pm}1.860$
			& $85.044{\pm}6.445$
			& $15.269{\pm}0.911$ \\
			
			Continuum Dropout
			& $1.971{\pm}0.371$
			& $2.482{\pm}0.095$
			& $1.785{\pm}0.160$
			& $2.448{\pm}0.116$
			& $85.588{\pm}3.038$
			& $15.060{\pm}0.173$
			& $87.781{\pm}2.494$
			& $15.188{\pm}0.384$ \\
			
			\midrule
			
			\textbf{ReC-SDE}
			& $\mathbf{1.363{\pm}0.069}$
			& $\mathbf{2.269{\pm}0.052}$
			& $\mathbf{1.341{\pm}0.045}$
			& $\mathbf{2.224{\pm}0.036}$
			& $\mathbf{75.064{\pm}3.859}$
			& $\mathbf{13.496{\pm}0.309}$
			& $\mathbf{75.511{\pm}4.322}$
			& $\mathbf{13.779{\pm}0.511}$ \\
			
			\textbf{HReC-SDE}
			& $\underline{1.396{\pm}0.143}$
			& $\underline{2.277{\pm}0.099}$
			& $1.423{\pm}0.063$
			& $2.279{\pm}0.060$
			& $\underline{76.123{\pm}4.807}$
			& $\underline{13.943{\pm}0.544}$
			& $89.237{\pm}21.872$
			& $15.446{\pm}3.050$ \\
			
			\bottomrule
		\end{tabular}%
	}
\end{table}

\subsection{Cross series statistical comparison}
\label{subsec:cross_series_results}

We conduct a cross series statistical comparison to
evaluate the consistency of forecasting performance
across the six financial volatility datasets.
The Friedman test yields
$\chi^2(11)=51.821$ with $p=2.94\times10^{-7}$,
indicating significant differences in performance
ranks among the twelve evaluated models.
As reported in Table~\ref{tab:rec_sde_statistical_test},
ReC-SDE and HReC-SDE achieve the lowest average rank
of $1.500$, outperforming all competing models in
the overall ranking. ReC-SDE obtains lower MSE than
each of the ten benchmark models on all six datasets,
with an exact one sided Wilcoxon signed rank
$p$ value of $0.0156$ for each comparison. In
contrast, ReC-SDE and HReC-SDE each achieve lower
MSE on three datasets, with their pairwise comparison
yielding $p=0.4219$. These findings demonstrate
consistent empirical advantages of the proposed
models over the evaluated baselines, while neither
proposed model establishes a statistically supported
advantage over the other.

\subsection{Ablation analysis}
\label{subsec:ablation}

We conduct an ablation study on S\&P~500 to evaluate
the contribution of the principal components of ReC-SDE
and HReC-SDE. Each variant is retrained using the
corresponding seed specific hyperparameters of the full
model without additional optimization.
Figure~\ref{fig:rec_hrec_ablation} compares the MSE
and Gaussian CRPS of the different configurations.

For ReC-SDE, the complete model achieves the lowest
MSE and CRPS among all evaluated variants. Removing
the observation path derivative produces the largest
deterioration among the individual component removals,
increasing MSE by approximately 86.3\% and CRPS by
44.3\%. Removing spectral normalization increases
MSE by 39.3\%, whereas eliminating latent mean
reversion produces a smaller increase of 5.4\%.
The variants with drift dynamics independent of
the observation path also exhibit substantially
higher errors. These results demonstrate the
importance of directly incorporating the observed
control path into the latent dynamics, together
with the contributions of mean reversion and
spectral normalization to forecasting accuracy.

Similarly, the complete HReC-SDE achieves the
lowest MSE and CRPS among its evaluated variants.
Removing the observation path derivative increases
MSE by approximately 93.1\% and CRPS by 48.1\%,
representing the largest deterioration among its
individual component removals. Removing latent
mean reversion increases MSE by 5.3\%, while
alternative variance and diffusion formulations,
including GARCH only and unmodulated diffusion
variants, also produce higher forecasting errors.
The variants without observation path conditioning
exhibit particularly large errors. These findings
confirm the importance of observation driven
control in both proposed models and demonstrate
the benefit of retaining their respective
mean-reverting and structured diffusion
formulations for the evaluated volatility series.

\clearpage

\section{Conclusion}
\label{sec:conclusion}

This work introduced ReC-SDE and HReC-SDE for financial
volatility forecasting. ReC-SDE explicitly decomposes the
latent drift into learnable coordinate-wise mean reversion
and observation path-controlled neural dynamics, allowing
the model to respond directly to observed fluctuations
while providing a restoring mechanism to counteract excessive latent state growth. HReC-SDE extends this formulation through a novel variance-augmented diffusion mechanism that decouples the overall magnitude of stochastic variation from its coordinate-wise modulation. Under the stated assumptions, we established finite-horizon well-posedness, strict positivity of the HReC-SDE variance process, dissipativity, and initial-state perturbation bounds, as well as almost-sure exponential stability of the ReC-SDE under stronger conditions. Both proposed models consistently outperformed all ten
competing forecasting methods in terms of mean squared
error across six financial volatility series, achieving
MSE reductions ranging from 5.35\% to 35.31\% for the best
proposed model relative to the strongest competing baseline
on each series. Both models attained the lowest average
Friedman rank, while HReC-SDE achieved the lowest QLIKE
on four series. The ablation experiments identified
observation path control as the most influential individual
architectural component and demonstrated the forecasting
benefits of explicit mean reversion in both models.
ReC-SDE further maintained its point forecasting advantage
across the evaluated lookback lengths, forecast horizons,
and missing observation settings. These findings support
the effectiveness of structured mean-reverting stochastic
dynamics for financial volatility forecasting.

Despite these findings, trajectory MSE training does not
explicitly optimize predictive calibration, and the reported
Gaussian CRPS does not establish calibration of the native
SDE predictive distributions. The HReC-SDE variance process
also evolves without direct observation conditioning and
should not be interpreted as an estimate of market volatility.
Future work will investigate probabilistic training objectives,
predictive calibration, and observation-conditioned variance
dynamics.

\section*{Declarations}
\subsection*{Data availability}

The financial market data used in this study are publicly
available through Yahoo Finance
(\url{https://finance.yahoo.com/}).

\subsection*{The Use of Large Language Models (LLMs)}
\label{app:llm}

LLMs were used only as supporting tools for language polishing, grammar correction, improving clarity and presentation, and limited assistance with writing and debugging specific parts of the code. All methodological development, experiments, analyses, results, and scientific conclusions were independently carried out, thoroughly reviewed, and verified by the authors.

\subsection*{Declaration of competing interest}

The authors declare that they have no known competing
financial interests or personal relationships that could
have appeared to influence the work reported in this paper.
\subsection*{Funding}
Not applicable
\subsection*{Acknowledgments}Not applicable

\bibliographystyle{cas-model2-names}
\bibliography{ReC-SDE_refs}

@article{abdulla2022,
	author  = {Abdulla, Suhail Najm and Alwan, Heba Dhaher},
	title   = {Using {APGARCH/AVGARCH} Models Gaussian and
	Non-{G}aussian for Modeling Volatility
	Exchange Rate},
	journal = {International Journal of Nonlinear Analysis
	and Applications},
	volume  = {13},
	number  = {1},
	pages   = {3029--3038},
	year    = {2022},
	doi     = {10.22075/ijnaa.2022.6035}
}

@article{ansari2024chronos,
	author = {Ansari, Abdul Fatir and Stella, Lorenzo
	and Turkmen, Ali Caner and Zhang, Xiyuan
	and Mercado, Pedro and Shen, Huibin
	and Shchur, Oleksandr
	and Rangapuram, Syama Sundar
	and Arango, Sebastian Pineda
	and Kapoor, Shubham and Zschiegner, Jasper
	and Maddix, Danielle C. and Wang, Hao
	and Mahoney, Michael W. and Torkkola, Kari
	and Wilson, Andrew Gordon
	and Bohlke-Schneider, Michael
	and Wang, Bernie},
	title   = {{Chronos}: {L}earning the Language
	of Time Series},
	journal = {Transactions on Machine Learning Research},
	year    = {2024},
	url     = {https://arxiv.org/abs/2403.07815}
}

@article{ansari2025chronos,
	title={Chronos-2: {F}rom Univariate to Universal Forecasting},
	author={Ansari, Abdul Fatir and Shchur, Oleksandr and K{\"u}ken, Jaris and Auer, Andreas and Han, Boran and Mercado, Pedro and Rangapuram, Syama Sundar and Shen, Huibin and Stella, Lorenzo and Zhang, Xiyuan and Goswami, Mononito and Kapoor, Shubham and Maddix, Danielle C. and Guerron, Pablo and Hu, Tony and Yin, Junming and Erickson, Nick and Desai, Prateek Mutalik and Wang, Hao and Rangwala, Huzefa and Karypis, George and Wang, Yuyang and Bohlke-Schneider, Michael},
	journal={arXiv preprint arXiv:2510.15821},
	year={2025}
}

@article{baillie1996,
	author  = {Baillie, Richard T. and Bollerslev, Tim
	and Mikkelsen, Hans Ole},
	title   = {Fractionally Integrated Generalized
	Autoregressive Conditional Heteroskedasticity},
	journal = {Journal of Econometrics},
	volume  = {74},
	number  = {1},
	pages   = {3--30},
	year    = {1996},
	doi     = {10.1016/S0304-4076(95)01749-6}
}

@article{bera2026xlstm,
  title   = {A heteroscedasticity-based extended long short term
             memory network for volatility forecasting and risk assessment},
  author  = {Bera, Koushik and Bhambu, Aryan and Selvaraju, N.},
  journal = {Applied Soft Computing},
  volume  = {201},
  pages   = {115627},
  year    = {2026},
  doi     = {10.1016/j.asoc.2026.115627}
}

@article{bhambu2025gamm,
  title   = {High frequency volatility forecasting and risk assessment
             using neural networks-based heteroscedasticity model},
  author  = {Bhambu, Aryan and Bera, Koushik and Natarajan, Selvaraju
             and Suganthan, Ponnuthurai Nagaratnam},
  journal = {Engineering Applications of Artificial Intelligence},
  volume  = {149},
  pages   = {110397},
  year    = {2025},
  doi     = {10.1016/j.engappai.2025.110397}
}

@article{bollerslev1986generalized,
	title={Generalized autoregressive conditional heteroskedasticity},
	author={Bollerslev, Tim},
	journal={Journal of econometrics},
	volume={31},
	number={3},
	pages={307--327},
	year={1986},
	publisher={Elsevier}
}

@article{brockwell2006continuous,
	title={Continuous-Time {GARCH} Processes},
	author={Brockwell, Peter and Chadraa, Erdenebaatar and Lindner, Alexander},
	journal={The Annals of Applied Probability},
	volume={16},
	number={2},
	pages={790--826},
	year={2006},
	doi={10.1214/105051606000000150}
}

@inproceedings{chen2018neuralode,
	title={Neural Ordinary Differential Equations},
	author={Chen, Ricky T. Q. and Rubanova, Yulia and Bettencourt, Jesse and Duvenaud, David},
	booktitle={Advances in Neural Information Processing Systems},
	volume={31},
	pages={6571--6583},
	year={2018}
}

@inproceedings{cho2014,
	author    = {Cho, Kyunghyun and van Merri{\"e}nboer, Bart
	and Gulcehre, Caglar and Bahdanau, Dzmitry
	and Bougares, Fethi and Schwenk, Holger
	and Bengio, Yoshua},
	title     = {Learning Phrase Representations using
	{RNN} {E}ncoder--{D}ecoder for Statistical
	Machine Translation},
	booktitle = {Proceedings of the 2014 Conference on
	Empirical Methods in Natural Language
	Processing (EMNLP)},
	pages     = {1724--1734},
	year      = {2014},
	publisher = {Association for Computational Linguistics},
	doi       = {10.3115/v1/D14-1179},
	url       = {https://aclanthology.org/D14-1179/}
}

@article{elman1990,
	author  = {Elman, Jeffrey L.},
	title   = {Finding Structure in Time},
	journal = {Cognitive Science},
	volume  = {14},
	number  = {2},
	pages   = {179--211},
	year    = {1990},
	doi     = {10.1207/s15516709cog1402_1}
}

@article{engle1982autoregressive,
	title={Autoregressive conditional heteroscedasticity with estimates of the variance of United Kingdom inflation},
	author={Engle, Robert F},
	journal={Econometrica: Journal of the econometric society},
	pages={987--1007},
	year={1982},
	publisher={JSTOR}
}

@article{friedman1937ranks,
	author  = {Friedman, Milton},
	title   = {The Use of Ranks to Avoid the Assumption of Normality Implicit in the Analysis of Variance},
	journal = {Journal of the American Statistical Association},
	volume  = {32},
	number  = {200},
	pages   = {675--701},
	year    = {1937},
	doi     = {10.1080/01621459.1937.10503522}
}

@article{hochreiter1997,
	author  = {Hochreiter, Sepp and Schmidhuber, J{\"u}rgen},
	title   = {Long Short-{T}erm Memory},
	journal = {Neural Computation},
	volume  = {9},
	number  = {8},
	pages   = {1735--1780},
	year    = {1997},
	doi     = {10.1162/neco.1997.9.8.1735}
}

@article{hornik1989,
	author  = {Hornik, Kurt and Stinchcombe, Maxwell
	and White, Halbert},
	title   = {Multilayer Feedforward Networks Are
	Universal Approximators},
	journal = {Neural Networks},
	volume  = {2},
	number  = {5},
	pages   = {359--366},
	year    = {1989},
	doi     = {10.1016/0893-6080(89)90020-8}
}

@inproceedings{jhin2023leap,
	title={Learnable Path in Neural Controlled Differential Equations},
	author={Jhin, Sheo Yon and Jo, Minju and Kook, Seungji and Park, Noseong},
	booktitle={Proceedings of the AAAI Conference on Artificial Intelligence},
	volume={37},
	number={7},
	pages={8014--8022},
	year={2023},
	doi={10.1609/aaai.v37i7.25969}
}

@article{jhin2024ancde,
	title={Attentive Neural Controlled Differential Equations for Time-Series Classification and Forecasting},
	author={Jhin, Sheo Yon and Shin, Heejoo and Kim, Sujie and Hong, Seoyoung and Jo, Minju and Park, Solhee and Park, Noseong and Lee, Seungbeom and Maeng, Hwiyoung and Jeon, Seungmin},
	journal={Knowledge and Information Systems},
	volume={66},
	number={3},
	pages={1885--1915},
	year={2024},
	doi={10.1007/s10115-023-01977-5}
}

@inproceedings{kidger2020neuralcde,
	title={Neural Controlled Differential Equations for Irregular Time Series},
	author={Kidger, Patrick and Morrill, James and Foster, James and Lyons, Terry},
	booktitle={Advances in Neural Information Processing Systems},
	volume={33},
	pages={6696--6707},
	year={2020}
}

@inproceedings{kidger2021neuralsdegan,
	title={Neural {SDE}s as Infinite-Dimensional {GAN}s},
	author={Kidger, Patrick and Foster, James and Li, Xuechen and Lyons, Terry},
	booktitle={Proceedings of the 38th International Conference on Machine Learning},
	volume={139},
	series={Proceedings of Machine Learning Research},
	pages={5453--5463},
	year={2021}
}

@inproceedings{lee2026continuum,
	title={Continuum Dropout for Neural Differential Equations},
	author={Lee, Jonghun and Oh, YongKyung and Kim, Sungil and Lim, Dong-Young},
	booktitle={Proceedings of the AAAI Conference on Artificial Intelligence},
	volume={40},
	number={27},
	pages={22796--22804},
	year={2026},
	doi={10.1609/aaai.v40i27.39442}
}

@inproceedings{li2020scalable,
	title={Scalable Gradients for Stochastic Differential Equations},
	author={Li, Xuechen and Wong, Ting-Kam Leonard and Chen, Ricky T. Q. and Duvenaud, David},
	booktitle={Proceedings of the Twenty Third International Conference on Artificial Intelligence and Statistics},
	volume={108},
	series={Proceedings of Machine Learning Research},
	pages={3870--3882},
	year={2020}
}

@phdthesis{markowitz1955portfolio,
	title={Portfolio selection},
	author={Markowitz, Harry M},
	year={1955},
	school={The University of Chicago}
}

@article{nelson1990arch,
	title={{ARCH} Models as Diffusion Approximations},
	author={Nelson, Daniel B.},
	journal={Journal of Econometrics},
	volume={45},
	number={1--2},
	pages={7--38},
	year={1990}
}

@article{nelson1991,
	author  = {Nelson, Daniel B.},
	title   = {Conditional Heteroskedasticity in Asset
	Returns: {A} New Approach},
	journal = {Econometrica},
	volume  = {59},
	number  = {2},
	pages   = {347--370},
	year    = {1991},
	doi     = {10.2307/2938260}
}

@inproceedings{oh2024stable,
	title={Stable Neural Stochastic Differential Euations in Analyzing Irregular Time Series Data},
	author={Oh, YongKyung and Lim, Dongyoung and Kim, Sungil},
	booktitle={International Conference on Learning Representations},
	volume={2024},
	pages={38231--38262},
	year={2024}
}

@inproceedings{rubanova2019latentode,
	title={Latent Ordinary Differential Equations for Irregularly-Sampled Time Series},
	author={Rubanova, Yulia and Chen, Ricky T. Q. and Duvenaud, David},
	booktitle={Advances in Neural Information Processing Systems},
	volume={32},
	pages={5321--5331},
	year={2019}
}

@article{tzen2019neuralsde,
	title={Neural Stochastic Differential Equations: {D}eep Latent Gaussian Models in the Diffusion Limit},
	author={Tzen, Belinda and Raginsky, Maxim},
	journal={arXiv preprint arXiv:1905.09883},
	year={2019}
}

@article{wilcoxon1945individual,
	title={Individual Comparisons by Ranking Methods},
	author={Wilcoxon, Frank},
	journal={Biometrics Bulletin},
	volume={1},
	number={6},
	pages={80--83},
	year={1945}
}

@article{bhambu2025randomized,
  title={Randomized deep Hopfield network with multiple output layers for volatility time series forecasting},
  author={Bhambu, Aryan and Natarajan, Selvaraju and Suganthan, Ponnuthurai Nagaratnam},
  journal={Neural Networks},
  pages={108207},
  year={2025},
  publisher={Elsevier}
}

\clearpage

\section{Extended experiment and analyses}
\label{app:extended_experiments}

\subsection{Close price forecasting}
\label{subsec:supp_closeprice}

Table~\ref{tab:gspc_dji_selected_results} presents the
close price forecasting results on S\&P~500 and DJI.
For this additional experiment, we select the eight
best performing models from the main volatility
forecasting comparisons in
Tables~\ref{tab:volatility_mse_mae} and
\ref{tab:volatility_qlike_crps}.
On S\&P~500, HReC-SDE achieves the lowest MSE and
Gaussian CRPS, reducing these errors by 5.19\%
and 1.44\%, respectively, compared with the
strongest competing baseline. ANCDE obtains the
lowest MAE, indicating competitive performance
under absolute error evaluation. On DJI, ReC-SDE
outperforms all comparison methods across all
three metrics, reducing MSE, MAE, and Gaussian
CRPS by 24.14\%, 11.57\%, and 14.23\%,
respectively, relative to the strongest competing
baseline. These results demonstrate the competitive
performance of the proposed models beyond volatility
forecasting, although the close price evaluation
is limited to two financial series.

\begin{table}
	\centering
	\caption{Close price forecasting performance on GSPC and DJI,
		reported as mean $\pm$ standard deviation across seeds.
		Metrics are scaled as indicated in the column headers.
		Lower values indicate better performance.}
	\label{tab:gspc_dji_selected_results}
	\setlength{\tabcolsep}{3.2pt}
	\renewcommand{\arraystretch}{1.10}
	
	\resizebox{\linewidth}{!}{%
		\begin{tabular}{lccc|ccc}
			\toprule
			\multirow{2}{*}{\textbf{Model}}
			& \multicolumn{3}{c|}{\textbf{GSPC}}
			& \multicolumn{3}{c}{\textbf{DJI}} \\
			\cmidrule(lr){2-4}
			\cmidrule(lr){5-7}
			& \textbf{MSE $(10^{4})$} $\downarrow$
			& \textbf{MAE $(10^{2})$} $\downarrow$
			& \textbf{CRPS $(10^{2})$} $\downarrow$
			& \textbf{MSE $(10^{6})$} $\downarrow$
			& \textbf{MAE $(10^{3})$} $\downarrow$
			& \textbf{CRPS $(10^{3})$} $\downarrow$ \\
			\midrule
			
			Neural SDE
			& $22.784{\pm}6.463$
			& $3.962{\pm}0.734$
			& $3.026{\pm}0.614$
			& $8.755{\pm}3.512$
			& $2.430{\pm}0.589$
			& $1.801{\pm}0.487$ \\
			
			Neural LSDE
			& $5.938{\pm}0.602$
			& $1.911{\pm}0.127$
			& $1.523{\pm}0.100$
			& $3.892{\pm}0.425$
			& $1.576{\pm}0.079$
			& $1.259{\pm}0.083$ \\
			
			Neural LNSDE
			& $12.046{\pm}7.263$
			& $2.632{\pm}0.915$
			& $2.237{\pm}0.898$
			& $8.410{\pm}9.625$
			& $2.006{\pm}1.262$
			& $1.714{\pm}1.250$ \\
			
			LEAP
			& $114.207{\pm}98.387$
			& $8.737{\pm}4.071$
			& $6.989{\pm}3.503$
			& $43.846{\pm}31.142$
			& $5.252{\pm}2.270$
			& $4.119{\pm}1.908$ \\
			
			ANCDE
			& $\underline{5.784{\pm}1.605}$
			& $\mathbf{1.787{\pm}0.234}$
			& $\underline{1.386{\pm}0.209}$
			& $2.614{\pm}1.852$
			& $1.262{\pm}0.460$
			& $0.949{\pm}0.408$ \\
			
			Continuum Dropout
			& $61.639{\pm}20.039$
			& $6.434{\pm}1.174$
			& $5.752{\pm}1.178$
			& $15.229{\pm}3.710$
			& $3.182{\pm}0.448$
			& $2.718{\pm}0.457$ \\
			
			\midrule
			
			\textbf{ReC-SDE}
			& $6.020{\pm}0.510$
			& $1.875{\pm}0.050$
			& $1.437{\pm}0.050$
			& $\mathbf{1.983{\pm}0.072}$
			& $\mathbf{1.116{\pm}0.030}$
			& $\mathbf{0.814{\pm}0.022}$ \\
			
			\textbf{HReC-SDE}
			& $\mathbf{5.484{\pm}0.750}$
			& $\underline{1.797{\pm}0.099}$
			& $\mathbf{1.366{\pm}0.092}$
			& $\underline{2.041{\pm}0.265}$
			& $\underline{1.138{\pm}0.086}$
			& $\underline{0.830{\pm}0.068}$ \\
			
			\bottomrule
		\end{tabular}%
	}
\end{table}

\subsection{Computational efficiency}
\label{subsec:supp_efficiency}

Table~\ref{tab:volatility_inference_time} reports 
inference time under the common timing protocol. The proposed models are
slower than the fastest ODE/CDE implementations on several datasets, and
HReC-SDE has the extra cost of integrating the scalar variance state. We
therefore treat runtime as an empirical trade-off rather than an advantage of
the method.

\begin{table}
	\centering
	\caption{Complete inference time (seconds),
		reported as mean $\pm$ standard deviation across seeds.
		Lower values indicate faster inference.}
	\label{tab:volatility_inference_time}
	\setlength{\tabcolsep}{4.0pt}
	\renewcommand{\arraystretch}{1.10}
	
	\resizebox{\linewidth}{!}{%
		\begin{tabular}{@{}lcccccc@{}}
			\hline
			\textbf{Model}
			& \textbf{S\&P 500}
			& \textbf{DJI}
			& \textbf{NIFTY 50}
			& \textbf{Gold}
			& \textbf{Silver}
			& \textbf{Natural Gas} \\
			\hline
			
			Neural ODE
			& $\underline{0.120 \pm 0.003}$
			& $\underline{0.098 \pm 0.017}$
			& $\mathbf{0.092 \pm 0.023}$
			& $\mathbf{0.051 \pm 0.038}$
			& $\underline{0.051 \pm 0.001}$
			& $\underline{0.050 \pm 0.021}$ \\
			
			Neural CDE
			& $\mathbf{0.079 \pm 0.023}$
			& $\mathbf{0.076 \pm 0.027}$
			& $0.078 \pm 0.023$
			& $\underline{0.059 \pm 0.024}$
			& $\mathbf{0.032 \pm 0.009}$
			& $\mathbf{0.036 \pm 0.007}$ \\
			
			Neural SDE
			& $0.249 \pm 0.014$
			& $0.212 \pm 0.044$
			& $0.152 \pm 0.053$
			& $0.122 \pm 0.048$
			& $0.068 \pm 0.015$
			& $0.084 \pm 0.020$ \\
			
			Neural GSDE
			& $0.288 \pm 0.165$
			& $0.234 \pm 0.124$
			& $\underline{0.116 \pm 0.011}$
			& $0.186 \pm 0.027$
			& $0.188 \pm 0.090$
			& $0.092 \pm 0.011$ \\
			
			Neural LSDE
			& $0.326 \pm 0.114$
			& $0.180 \pm 0.102$
			& $0.133 \pm 0.046$
			& $0.112 \pm 0.049$
			& $0.116 \pm 0.033$
			& $0.079 \pm 0.022$ \\
			
			Neural LNSDE
			& $0.245 \pm 0.153$
			& $0.233 \pm 0.126$
			& $0.136 \pm 0.008$
			& $0.174 \pm 0.048$
			& $0.107 \pm 0.038$
			& $0.095 \pm 0.050$ \\
			
			ANCDE
			& $0.136 \pm 0.088$
			& $0.108 \pm 0.040$
			& $0.170 \pm 0.080$
			& $0.101 \pm 0.046$
			& $0.084 \pm 0.033$
			& $0.097 \pm 0.011$ \\
			
			LEAP
			& $0.165 \pm 0.047$
			& $0.140 \pm 0.033$
			& $0.148 \pm 0.005$
			& $0.157 \pm 0.024$
			& $0.149 \pm 0.021$
			& $0.118 \pm 0.026$ \\
			
			Continuum Dropout
			& $1.295 \pm 0.090$
			& $1.820 \pm 0.750$
			& $1.723 \pm 0.544$
			& $1.369 \pm 0.621$
			& $0.700 \pm 0.165$
			& $0.937 \pm 0.342$ \\
			
			Chronos-2
			& $1.955 \pm 0.109$
			& $1.536 \pm 0.081$
			& $2.650 \pm 0.107$
			& $1.440 \pm 0.008$
			& $2.358 \pm 0.076$
			& $1.918 \pm 0.219$ \\
			
			\hline
			
			\textbf{ReC-SDE}
			& $0.180 \pm 0.096$
			& $0.273 \pm 0.140$
			& $0.169 \pm 0.036$
			& $0.220 \pm 0.102$
			& $0.137 \pm 0.026$
			& $0.110 \pm 0.011$ \\
			
			\textbf{HReC-SDE}
			& $0.327 \pm 0.027$
			& $0.250 \pm 0.098$
			& $0.125 \pm 0.026$
			& $0.196 \pm 0.054$
			& $0.120 \pm 0.010$
			& $0.126 \pm 0.045$ \\
			
			\hline
		\end{tabular}%
	}
\end{table}

\end{document}